%% file: arxiv.tex
\documentclass[10pt,twocolumn,letterpaper]{article}

\PassOptionsToPackage{table}{xcolor}
\usepackage[pagenumbers]{cvpr} 

\def\comtarxiv{1}
\input{preamble}
\definecolor{cvprblue}{rgb}{0.21,0.49,0.74}
\usepackage[pagebackref,breaklinks,colorlinks,allcolors=cvprblue]{hyperref}

\def\confName{CVPR}
\def\confYear{2027}

\title{Chain-of-Multimodal-Thought:\\Interleaved Textual and Latent Visual Reasoning}

\input{authors}

\makeatletter
\patchcmd{\@maketitle}{\vskip .375in}{\vskip 0pt}{}{}
\patchcmd{\@maketitle}{\vspace*{24pt}}{\vspace*{12pt}}{}{}
\patchcmd{\@maketitle}{\vspace*{12pt}}{\vspace*{6pt}}{}{}
\makeatother

\begin{document}

\maketitle

\input{figures/introduction/teaser}

\input{sections/00_abstract}

\input{sections/01_introduction}
\input{sections/02_related_work}
\input{sections/03_method}

\input{sections/04_experiments}

\input{sections/05_ablations}
\input{sections/06_conclusion}

\input{sections/07_ai_use_statement}

{
  \small
  \bibliographystyle{ieeenat_fullname}
  \bibliography{references,method_refs,appendix_refs}
}

\clearpage
\appendix
\input{sections/08_appendix}

\end{document}

%% file: preamble.tex
\input{math_commands.tex}

\usepackage{tikz}
\usepackage{cuted} 
\input{styles/floats}

\newif\ifcomtdraftnotes
\ifcomtdraftnotes
  \newcommand{\bomin}[1]{\textcolor{blue}{Bomin: #1}}
  \newcommand{\qin}[1]{{\color{orange}[yiming: #1]}}
  \newcommand{\Junwei}[1]{{\color{red}[Junwei: #1]}}

\else
  \newcommand{\bomin}[1]{}
  \newcommand{\Junwei}[1]{}
  \newcommand{\qin}[1]{}

\fi

\newcommand{\ours}{CoMT}

\definecolor{tokGdino}{HTML}{F5D889}
\definecolor{tokGdepth}{HTML}{CDC8F6}
\definecolor{tokSam}{HTML}{F2B3AE}
\definecolor{tokPoint}{HTML}{A9DCD4}
\definecolor{comtBg}{HTML}{FFF7DE}   
\definecolor{comtMain}{HTML}{C98500} 
\DeclareRobustCommand{\comttok}[2]{{\setlength{\fboxsep}{0.7pt}\colorbox{#1!60}{\vphantom{Ag}\ttfamily\small #2}}}
\newcommand{\gdino}{\comttok{tokGdino}{gdino}}
\newcommand{\gdepth}{\comttok{tokGdepth}{gdepth}}
\newcommand{\local}{\comttok{tokSam}{instance}}
\newcommand{\localempty}{\texttt{<instance\_empty>}}
\newcommand{\point}{\comttok{tokPoint}{point}}

\ifdefined\comtarxiv
  \newcommand{\comtmainref}[1]{\ref{#1}}
  \newcommand{\comtsuppref}[1]{\ref{#1}}
\else
  \newcommand{\comtmainref}[1]{\ref*{main:#1}}
  \newcommand{\comtsuppref}[1]{\ref*{supp:#1}}
\fi

%% file: math_commands.tex
\usepackage{amsmath,amsfonts,bm}

\def\eqref#1{equation~\ref{#1}}

\def\1{\bm{1}}

\DeclareMathAlphabet{\mathsfit}{\encodingdefault}{\sfdefault}{m}{sl}
\SetMathAlphabet{\mathsfit}{bold}{\encodingdefault}{\sfdefault}{bx}{n}



%% file: styles/floats.tex
\usepackage{array}
\usepackage{tabularx}
\usepackage{placeins}
\usepackage{microtype}
\newcommand{\tablestyle}{%
    \fontsize{8}{9.5}\selectfont
    \setlength{\tabcolsep}{4pt}%
    \renewcommand{\arraystretch}{1.1}%
}

%% file: authors.tex
\author{\parbox{0.96\textwidth}{\centering
\normalsize
Bomin Wei\textsuperscript{1}\quad Junwei Yu\textsuperscript{2}\quad
Yiming Qin\textsuperscript{3}\quad Konstantinos Kallidromitis\textsuperscript{4}\\[4pt]
Jiaxin Ge\textsuperscript{2}\quad Trevor Darrell\textsuperscript{2}\quad
XuDong Wang\textsuperscript{3,2,*}\\[7pt]
\small
\textsuperscript{1}University of California, Los Angeles\qquad
\textsuperscript{2}University of California, Berkeley\\[3pt]
\textsuperscript{3}Duke University\qquad \textsuperscript{4}Panasonic\\[4pt]
\textsuperscript{*}Corresponding author.
}}

%% file: figures/introduction/teaser.tex
\begin{strip}
    \centering
    \includegraphics[width=0.96\linewidth]{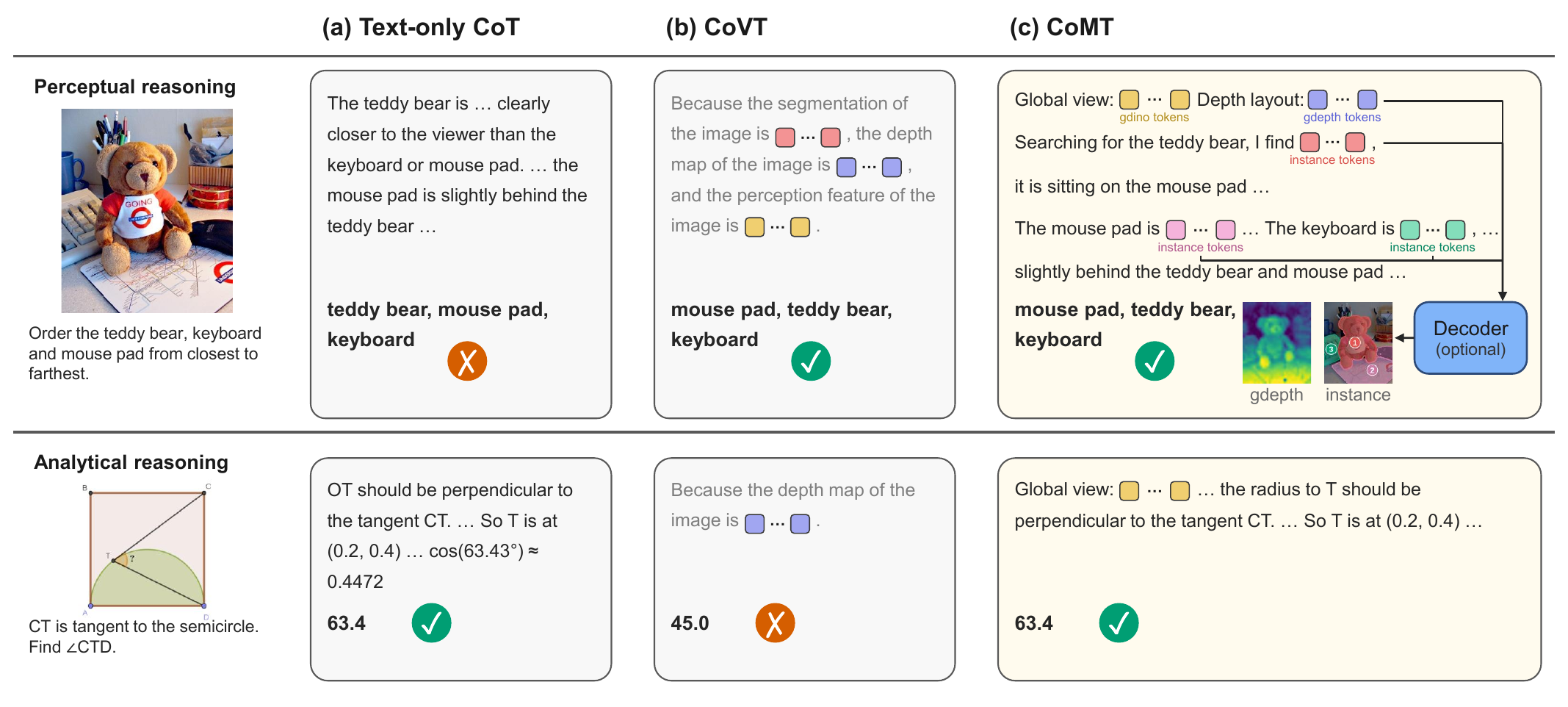}
    \captionsetup{hypcap=false}
    \vspace{-8pt}
    \captionof{figure}{
        {\textbf{Chain-of-Multimodal-Thought: Interleaving textual reasoning with continuous visual tokens.} 
        Textual CoT~\cite{wei2022chain} can express a mathematical derivation step by step, but perceptual details such as depth and object boundaries are difficult to describe precisely in words. Latent visual CoT~\cite{qin2025covt} can encode these details in continuous visual tokens, though gains in perception can come at the cost of analytical reasoning. 
        For example, (a)~text-only CoT~\cite{wei2022chain} derives the correct angle but misorders the objects by depth, while (b)~CoVT~\cite{qin2025covt} orders the objects correctly but gives an incorrect angle without showing a derivation.
        (c)~\ours{} answers both questions correctly. It localizes each object as it compares their depths and works through the geometry problem in text.
        Colored squares denote visual tokens. The depth map and numbered instance masks are decoded from the corresponding latents for visualization only. Ellipses indicate omitted text.}
    }
    \captionsetup{hypcap=true}
    \label{fig:introduction:teaser}
\end{strip}

%% file: sections/00_abstract.tex
\begin{abstract}
Textual chain-of-thought (CoT) helps language models solve complex problems through intermediate reasoning steps expressed in words, but visual details such as depth and object boundaries are difficult to describe precisely in text.
Latent visual CoT can encode these details in continuous visual tokens, though gains in perception can come at the cost of analytical reasoning.
We introduce Chain-of-Multimodal-Thought (CoMT), which interleaves free-form text with continuous visual thoughts to improve perceptual reasoning while preserving the analytical strengths of textual CoT.
The model begins with a visual summary of the scene and generates object-level visual latents as it refers to individual objects in the text.
During supervised warm-up, we distill knowledge from three frozen vision experts into these latents. DINOv2 and Depth Anything V2 supervise scene semantics and depth, respectively, while SAM~3 provides instance-level supervision for localizing individual objects.
To encourage the model to use its visual latents, we block direct attention from text tokens to image patches on a random subset of warm-up examples.
We then post-train CoMT with reinforcement learning (RL). The sequence-level reward includes depth and object-grounding terms only for correctly answered natural-image questions, while on-policy distillation from a text-only teacher guides the textual reasoning steps on math and chart questions.
Across 16 multimodal benchmarks, CoMT outperforms CoVT-4B by 4.8 points on average.
Compared with Vero, a text-only RL baseline trained from the same base model on the same RL data, CoMT improves average accuracy on perception-centric benchmarks by 2.0 points and maintains comparable average scores on text reasoning-centric benchmarks. 
\end{abstract}

%% file: sections/01_introduction.tex
\section{Introduction}
\label{sec:intro}

Reasoning about an image often requires a vision-language model (VLM) to combine what it sees with what it knows.
Textual chain-of-thought (CoT) gives the model a way to work through a calculation or apply a rule over several steps~\citep{wei2022chain,xu2024llavacot,dong2025insightv,huang2025visionr1}.
Yet some visual details, such as an object's boundary or its depth relative to a nearby surface, are difficult to describe precisely in words.
How can a VLM retain these perceptual details within its chain of thought while preserving the analytical strengths of textual CoT?

Recent work on latent visual CoT takes a step toward answering this question by training VLMs to encode perceptual details in continuous visual tokens~\citep{qin2025covt,li2025latentvisual,yang2025mirage}.
In CoVT~\citep{qin2025covt}, for example, depth and segmentation targets supervise what the visual tokens encode, but these targets alone provide little guidance on how to use those tokens in subsequent textual reasoning steps.
Figure~\ref{fig:introduction:teaser} illustrates the complementary strengths of the two approaches.
CoVT correctly orders three objects by depth, while text-only CoT reverses the order of the teddy bear and the mouse pad.
On the geometry question, text-only CoT recognizes that the radius is perpendicular to the tangent at the point of tangency and uses this relation to derive the correct angle. CoVT gives an incorrect answer without showing a derivation.

We address this gap with \textbf{Chain-of-Multimodal-Thought (\ours)}, which interleaves free-form text with continuous visual tokens and trains the model to draw on these tokens as it reasons.
Each reasoning chain begins with a short sequence of visual tokens that summarizes the scene and, for natural images, its depth layout.
As the text refers to individual objects, the model can generate object-level tokens that encode their locations.
Later textual steps can attend to both the scene-level and object-level tokens, for example when comparing the depths of two objects mentioned at different points in the chain.

During supervised warm-up, we distill knowledge from frozen vision experts into the visual tokens.
DINOv2~\cite{oquab2024dinov2} and Depth Anything V2~\cite{yang2024depthanythingv2} supervise scene semantics and depth, respectively, while SAM~3~\cite{carion2026sam3} provides instance-level supervision for localizing individual objects.
To encourage the model to use these visual latents, we block direct attention from text tokens to image patches on a random subset of warm-up examples.
We then post-train the model with reinforcement learning (RL).
The sequence-level reward includes depth and object-grounding terms only for correctly answered natural-image questions.
Each group of visual tokens is also scored against its vision expert, and the normalized quality score adjusts the advantage at the group's start token.
On math and chart questions, on-policy distillation~\cite{agarwal2024gkd} from a text-only teacher guides the textual steps in the model's own sampled responses.

At inference, \ours{} reasons directly with the visual tokens it generates.
For visualization, we can optionally decode the scene-level depth tokens into a depth map and the object-level tokens into instance masks.

We evaluate \ours{} on 16 vision-language benchmarks (Table~\ref{tab:main_results}).
To test whether better perception comes at a cost to analytical reasoning, we compare \ours{} with Vero~\cite{sarch2026vero}, a text-only RL baseline trained from the same base model on the same RL data. 
Compared with Vero, \ours{} improves average accuracy on perception-centric benchmarks by 2.0 points (71.4 vs.\ 69.4) and maintains comparable average accuracy on reasoning-centric benchmarks (69.8 vs.\ 70.0).
Across all 16 benchmarks, \ours{} achieves the highest average score among the models compared (70.9), outperforming Chain-of-Visual-Thought-4B~\citep{qin2025covt} by 4.8 points.

Our contributions are as follows.
\begin{itemize}
    \item We examine a tradeoff in latent visual reasoning: gains on perception-centric benchmarks can come at the cost of accuracy on reasoning-centric benchmarks (Table~\ref{tab:main_results}).
    \item We introduce \ours{}, which interleaves free-form textual reasoning with scene-level and object-level visual tokens. Supervised warm-up grounds these tokens in perceptual targets, and RL trains visual grounding and textual reasoning jointly (Sec.~\ref{sec:method}).
    \item Across 16 benchmarks, \ours{} outperforms CoVT-4B by 4.8 points on average. Against Vero, it gains 2.0 points on perception-centric benchmarks while maintaining comparable accuracy on reasoning-centric benchmarks (Table~\ref{tab:main_results}).
\end{itemize}

%% file: sections/02_related_work.tex
\section{Related Work}
\label{sec:related_work}
\input{tables/related_work/reasoning_paradigms}

\noindent{\bfseries Text and latent visual reasoning.}
Multimodal reasoning methods differ mainly in where the intermediate steps live.
\textbf{Text-only CoT} keeps every step in natural language and strengthens it through structured rationales, long-chain supervision and reinforcement learning~\citep{xu2024llavacot,dong2025insightv,huang2025visionr1,zhang2025r1vl}, which suits analytical reasoning such as multi-step math and chart derivations.
Some methods incorporate explicit spatial information into CoT by representing points or bounding boxes as text tokens~\citep{lu2026thinking,zhang2026thinkinggrounding,lu2025rsvp}; their intermediate representations therefore remain textual.
Following continuous latent reasoning in language models~\citep{hao2024coconut}, \textbf{latent visual CoT} reasons with continuous visual latents placed in the trajectory~\citep{yang2025mirage,li2025latentvisual,qin2025covt,jeon2026valr,liu2026dmlr,jiang2026univlr,li2026latentimplicit,ray2026mulltokens,wang2026monet}.
These continuous visual features carry dense cues that words describe poorly, which benefits perceptual reasoning such as judging relative depth or locating small objects.
Unlike these methods, \ours{} interleaves free-form text with both scene-level and object-level visual tokens (Table~\ref{tab:reasoning_paradigms}).

\noindent{\bfseries Reinforcement learning for multimodal reasoning.}
\textbf{(I) RL training techniques.}
Reinforcement learning with verifiable rewards (RLVR) has improved reasoning in language models~\citep{shao2024deepseekmath,guo2025deepseekr1}.
Group-based policy optimization such as GRPO and GSPO replaces the learned value model with a group baseline~\citep{shao2024deepseekmath,zheng2025gspo}, and DAPO decouples the clipping range and filters prompts by dynamic sampling to keep large-scale training stable~\citep{yu2025dapo}.
Token-level advantages and dense process rewards provide finer-grained credit assignment~\citep{cui2025prime,tan2025gtpo,li2026oar}.
Complementing these RL methods, on-policy distillation provides teacher supervision on student-generated trajectories~\citep{agarwal2024gkd,yang2025qwen3}.
\textbf{(II) RL for VLMs.}
Recent work extends RLVR to vision-language models to improve multimodal reasoning~\citep{huang2025visionr1,zhang2025r1vl,shen2025vlmr1,liu2025visualrft,sarch2026vero}.
Some methods directly reward visual localization using the IoU of predicted bounding boxes represented as text~\citep{liu2025visualrft,shen2025vlmr1}.
Latent visual CoT methods have begun to train their visual tokens with RL~\citep{li2025latentvisual,wang2026monet,zhu2026silence}, but reward the answer or the attention that later text pays to the latents~\citep{wang2026monet,zhu2026silence} rather than what the latents encode.
\ours{} draws on the training methods in (I) and extends the visual reward design discussed in (II) to continuous visual tokens.

%% file: tables/related_work/reasoning_paradigms.tex
\begin{table*}[t]
    \centering
    \tablestyle
    \setlength{\tabcolsep}{3pt}
    \newcommand{\lightrule}{\arrayrulecolor{black!18}\specialrule{0.4pt}{0pt}{0pt}\arrayrulecolor{black}}
    \begin{tabularx}{\textwidth}{@{}l*{4}{>{\centering\arraybackslash}p{0.026\textwidth}}@{\hspace{6pt}}>{\raggedright\arraybackslash}X@{}}
        \toprule
        \textbf{Paradigm} & \textbf{Txt.} & \textbf{Lat.} & \textbf{Scn.} & \textbf{Obj.} & \textbf{Representative works} \\
        \midrule
        Text-only CoT & $\checkmark$ & -- & -- & -- &
        LLaVA-CoT~\citep{xu2024llavacot},
        Insight-V~\citep{dong2025insightv},
        Vision-R1~\citep{huang2025visionr1},
        R1-VL~\citep{zhang2025r1vl} \\
        \lightrule
        Text-only CoT + coords. & $\checkmark$ & -- & -- & $\checkmark$ &
        Thinking with Visual Primitives~\citep{lu2026thinking},
        Thinking with Visual Grounding~\citep{zhang2026thinkinggrounding},
        RSVP~\citep{lu2025rsvp} \\
        \lightrule
        Latent CoT & $\checkmark$ & $\checkmark$ & -- & -- &
        Mirage~\citep{yang2025mirage},
        VaLR~\citep{jeon2026valr},
        Monet~\citep{wang2026monet},
        DMLR~\citep{liu2026dmlr} \\
        & -- & $\checkmark$ & -- & -- &
        LVR~\citep{li2025latentvisual},
        UniVLR~\citep{jiang2026univlr},
        LIVR~\citep{li2026latentimplicit},
        Mull-Tokens~\citep{ray2026mulltokens} \\
        \lightrule
        Latent visual CoT & -- & $\checkmark$ & $\checkmark$ & -- &
        CoVT~\citep{qin2025covt} \\
        \midrule
        \rowcolor{comtBg}
        \textbf{Text + latent visual CoT} & $\checkmark$ & $\checkmark$ & $\checkmark$ & $\checkmark$ & \textbf{CoMT (Ours)} \\
        \bottomrule
    \end{tabularx}
    \caption{
    \textbf{Comparison of intermediate reasoning representations in \ours{} and prior methods.}
    Among the methods shown, \ours{} is the only one that interleaves free-form text with both scene-level and object-level visual latents.
    This lets the model refer to a specific object as it reasons in text while retaining the scene context needed to interpret that object, for example when comparing its depth with that of another object.
    \textbf{Txt.} and \textbf{Lat.} denote free-form text and continuous latent tokens, respectively. \textbf{Scn.} denotes an explicit scene representation supervised by vision experts and decodable into dense maps, such as depth maps or segmentation masks, and \textbf{Obj.} denotes a step grounded in a specific object.}
    \label{tab:reasoning_paradigms}
\end{table*}

%% file: sections/03_method.tex
\section{Chain-of-Multimodal-Thought}
\label{sec:method}

\input{figures/method/overview}

\subsection{Interleaving Text and Visual Reasoning}
\label{sec:method_overview}

\input{tables/method/notation}

\noindent {\bf Preliminary.}
Given an image--question pair $(I,q)$, a vision-language model (VLM) generates an answer conditioned on the image and the question.
Textual chain-of-thought (CoT) introduces an intermediate sequence of text tokens that expresses the reasoning steps leading to the answer.
Latent visual reasoning extends this formulation by incorporating continuous visual representations into the reasoning sequence.
In CoVT~\citep{qin2025covt}, these representations are encoded in the hidden states of designated visual tokens.
They are trained using supervision from frozen vision experts, i.e., pretrained vision models that provide perceptual targets such as depth maps and segmentation masks.

\input{tables/experiments/main_results}

\noindent{\bfseries \ours{} reasoning overview.}
Building on this formulation, \ours{} interleaves textual reasoning with three types of CoVT style expert-supervised visual tokens:
(1) \gdino{} tokens that encode patch-level semantic features across the image,
(2) \gdepth{} tokens that encode pixel-level relative depth information, and
(3) \local{} tokens that encode the position, shape, and semantic features of individual objects, whose hidden states are projected into mask prompts for object-level segmentation (Table~\ref{tab:notation}).
\ours{} decides when to generate visual tokens throughout the reasoning process.
During autoregressive generation, text tokens can attend to all preceding visual tokens, allowing the model to combine visual evidence with knowledge to carry out subsequent reasoning steps and produce the final answer.

\subsection{Stage 1: Supervised Warm-up}
\label{sec:method_sft}

The supervised warm-up trains the VLM to interleave text and visual tokens using multimodal reasoning trajectories augmented with visual-token markers.

\noindent{\bfseries Visual token alignment.}
For each visual token family $m\in\{\gdino{},\gdepth{},\local{}\}$, a lightweight head $g_m$ maps its hidden states $H_m$ to the corresponding frozen expert's feature or prompt space.
The \gdino{} and \gdepth{} heads reconstruct DINOv2 features~\citep{oquab2024dinov2} and Depth Anything V2 depth maps~\citep{yang2024depthanythingv2}, respectively.
The \local{} head projects the hidden states into mask prompts for the SAM~3 decoder to segment the referred object~\citep{carion2026sam3}.
We jointly optimize text generation and visual alignment:
\begin{equation}
    \mathcal{L}_{\mathrm{SFT}}
    = \mathcal{L}_{\mathrm{CE}}
    + \sum_m \lambda_m\,\mathcal{L}_m
    \!\bigl(g_m(H_m),\,T_m(I)\bigr),
    \label{eq:sft_objective}
\end{equation}
where $\mathcal{L}_{\mathrm{CE}}$ is the next-token cross-entropy loss on text tokens, $T_m(I)$ denotes the corresponding expert target, and $\mathcal{L}_m$ is the family-specific alignment loss (Appendix~\comtsuppref{app:sft_losses}).

\noindent{\bfseries Attention bottleneck.}
To ensure the VLM can use its latent visual tokens when reasoning in text space, we introduce an attention bottleneck during training.
Without the bottleneck, text tokens can attend to the image patches directly, so the model can learn to answer from the image patches and ignore the visual tokens it generates.
On a random fraction of training examples, only the visual tokens can attend to the image patches, while all text tokens are blocked from them.
The text can therefore access the image only through the visual tokens.
The remaining examples keep the standard attention, so the model still works with full attention at inference time.
We provide more details in Appendix~\comtsuppref{app:bottleneck_details}.

\noindent {\bf SFT data construction.} We distill reasoning chains from a larger Qwen model on a mix of vision and reasoning data. A proprietary LLM then extracts from each chain the objects that need to be grounded, and SAM3 segments each object into instance masks. We label these masks on the image in the Set-of-Mark style~\citep{yang2023setofmark} and feed the labeled image to a proprietary LLM, which rewrites the chain with instance tokens, so that each instance token matches the object it refers to in the chain. Finally, a validator checks the object matching and the token–mask alignment, repairing or dropping the examples that fail. Detailed information is provided in Appendix~\comtsuppref{app:data}.

\subsection{Stage 2: Reinforcement Learning}
\label{sec:method_rl}
In Stage~2, we use reinforcement learning (RL) to jointly optimize latent visual reasoning and text-space reasoning toward correct answers.
During RL, \ours{} also learns when to reason with visual tokens and when to reason in text space.
Our RL training has three components:
(1) a sequence-level reward that scores the whole reasoning trajectory,
(2) a token-level advantage that credits each group of visual tokens for the quality of its encoded visual information, and
(3) on-policy distillation from a text-only reasoning teacher that strengthens text-space reasoning on analytical questions.

\noindent{\bfseries Sequence-level reward.}
Our sequence-level reward $R=R_{\mathrm{answer}}+R_{\mathrm{visual}}$ scores the correctness of the final answer and the quality of the generated visual tokens, with
\begin{equation}
    R_{\mathrm{visual}}=R_{\mathrm{gdino}}+R_{\mathrm{gdepth}}+R_{\mathrm{instance}}-R_{\mathrm{penalty}}.
    \label{eq:ground_reward}
\end{equation}
$R_{\mathrm{gdino}}$ rewards \ours{} for generating \gdino{} tokens for each image, with a bonus for how well they reconstruct DINOv2 features when the answer is correct.
$R_{\mathrm{gdepth}}$ rewards \ours{} for generating \gdepth{} tokens, with a bonus for how well their decoded depth map matches Depth Anything V2.
$R_{\mathrm{instance}}$ rewards \local{} tokens that locate the objects in the question, with a bonus for the quality of their decoded masks.
$R_{\mathrm{gdepth}}$ and $R_{\mathrm{instance}}$ are given only on natural images and only when the final answer is correct, so \ours{} cannot earn them with a wrong answer.
$R_{\mathrm{penalty}}$ penalizes \local{} tokens that refer to a non-existing object or repeat a previously mentioned object.

\input{figures/experiments/qualitative_reasoning}
\noindent{\bfseries Token-level advantage.}
The sequence-level reward gives the same advantage to every token in a sequence. 
This results in all visual tokens in the same sequence receive the same credit regardless of their quality.
We therefore add a token-level advantage that credits each group of visual tokens to encourage the model to output high-quality visual tokens.
During rollouts, the heads trained in Stage~1 decode each group of visual tokens and score its quality $q$ against the vision expert.
We normalize the quality score $q$ across the rollouts of the same prompt and add it to the advantage of the special start token that triggers following visual tokens:
\begin{equation}
    A \leftarrow A+\beta\,\mathrm{clip}(\tilde{q},-1,1),
    \label{eq:span_advantage}
\end{equation}
where $\tilde{q}$ is the normalized vision quality score and $\beta=0.5$.
Since this special start token is where \ours{} decides to generate visual tokens, \ours{} learns when generating visual tokens is helpful to answer the question.

\noindent{\bfseries On-policy distillation.}
Text-only reasoning models are already strong at analytical reasoning.
To preserve this strength in \ours{}, we apply on-policy distillation~\citep{agarwal2024gkd} on math and chart questions.
The teacher is a model trained with RL from the same base model on the same data but without visual tokens.
\ours{} samples its own trajectories, and a reverse-KL loss pulls its text-token distribution toward the teacher's:
\begin{equation}
    \mathcal{L}_{\mathrm{OPD}}=\frac{1}{|\mathcal{T}|}\sum_{t\in\mathcal{T}}\mathrm{KL}\bigl(\pi_\theta(\cdot\mid\tau_{<t})\,\big\|\,\pi_{\mathrm{teacher}}(\cdot\mid\tau_{<t})\bigr),
    \label{eq:opd}
\end{equation}
where $\mathcal{T}$ is the set of text tokens in the sequence.
The teacher therefore guides text-space reasoning without affecting the latent visual reasoning capability introduced by \ours{}.

%% file: figures/method/overview.tex
\begin{figure*}[t]
    \centering
    \definecolor{advup}{HTML}{2E7D32}
    \definecolor{advdown}{HTML}{C0392B}
    \includegraphics[width=0.98\textwidth]{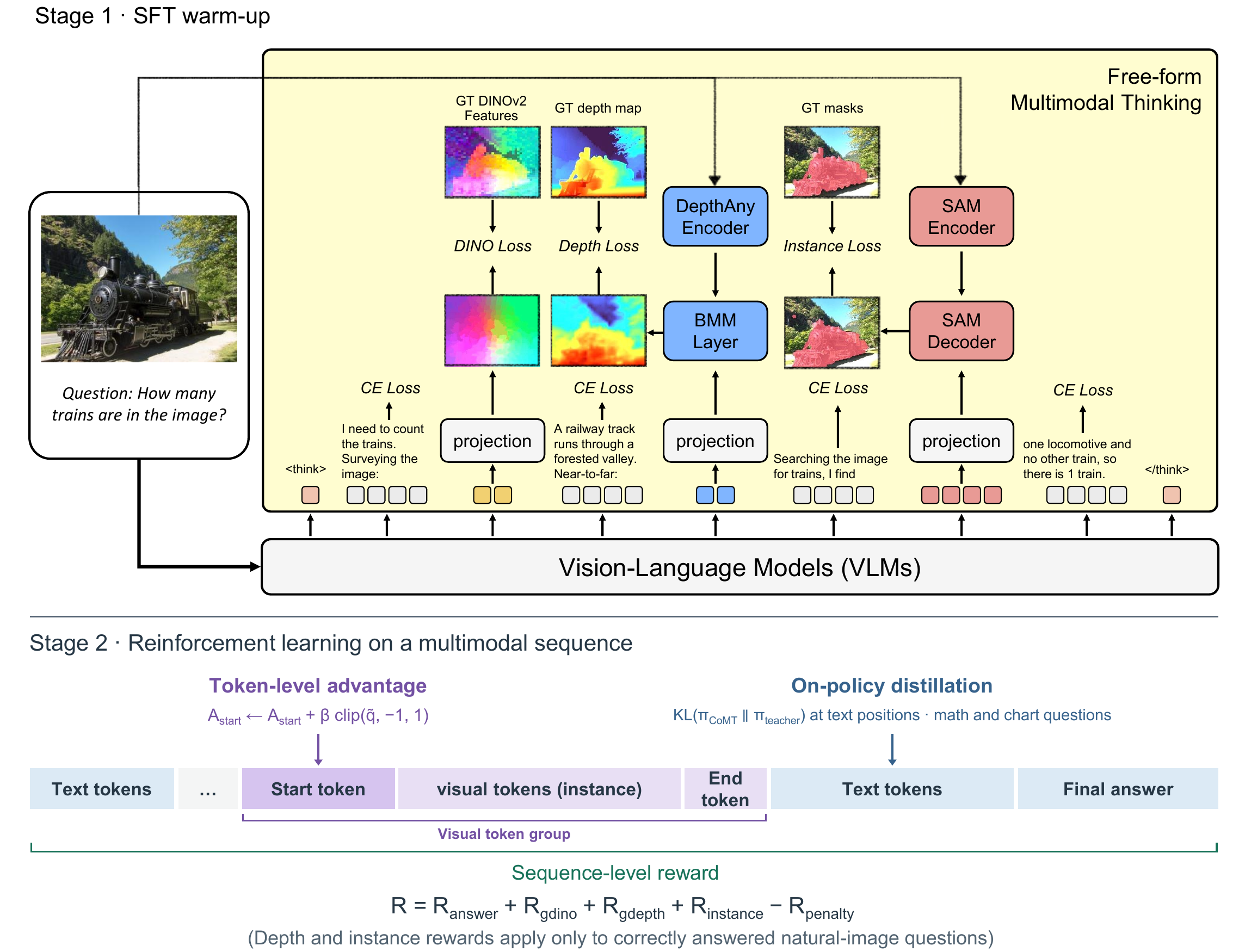}
    \vspace{-8pt}
    \caption{
    \textbf{Two-stage training of \ours{} for interleaved visual and textual reasoning.}
    \textbf{Top:} supervised fine-tuning warm-up stage. Each group of visual tokens is decoded and supervised against targets from a frozen vision expert, while text tokens are trained with $\mathcal{L}_{\mathrm{CE}}$. At inference, \ours{} reasons directly with its visual latents, and decoding is optional.
    \textbf{Bottom:} Reinforcement learning on a multimodal sequence. 
    The purple bracket marks an instance-level visual token group with visual tokens between its start and end tokens. The normalized quality score of the group adjusts the advantage at its start token. On math and chart questions, on-policy distillation guides the text tokens in the model's sampled response.
    The green bracket marks the full sequence. Its reward combines answer correctness and visual grounding, with a penalty for invalid visual token groups. Depth and instance rewards apply only to correctly answered natural-image questions.}
    \label{fig:method:overview}
\end{figure*}

%% file: tables/method/notation.tex
\begin{table}[t]
    \centering
    \tablestyle
    \begin{tabularx}{\linewidth}{@{}l c >{\raggedright\arraybackslash}X@{}}
        \toprule
        \textbf{Token type} & \textbf{\# vis tokens} & \textbf{Role} \\
        \midrule
        \gdino{} tokens & 16 & scene semantics \\
        \gdepth{} tokens & 4 & scene depth \\
        \local{} tokens & 4 & one object the question refers to \\
        \point{} & -- & refers to an earlier \local{} \\
        \bottomrule
    \end{tabularx}
    \caption{
    \textbf{Continuous visual tokens in \ours{} and their roles in the reasoning chain.}
    The \gdino{} tokens encode scene semantics, and the \gdepth{} tokens encode depth for natural images. Each \local{} tokens ground one object, and a later \point{} token can refer back to it. Token counts exclude the start and end tokens of each group.}
    \label{tab:notation}
\end{table}

%% file: tables/experiments/main_results.tex
\begin{table*}[t]
    \centering
    \fontsize{6.9}{8.2}\selectfont
    \renewcommand{\arraystretch}{1.12}
    \setlength{\tabcolsep}{0.15pt}
    \begin{tabularx}{\textwidth}{@{}l
        *{3}{>{\hsize=.94\hsize\centering\arraybackslash}X}
        >{\hsize=1.30\hsize\centering\arraybackslash}X
        *{5}{>{\hsize=.94\hsize\centering\arraybackslash}X}
        *{2}{>{\hsize=1.06\hsize\centering\arraybackslash}X}
        >{\hsize=1.30\hsize\centering\arraybackslash}X
        *{4}{>{\hsize=.94\hsize\centering\arraybackslash}X}
        *{3}{>{\hsize=1.00\hsize\centering\arraybackslash}X}@{}}
        \toprule
        & \multicolumn{11}{c}{\textbf{Perception-centric}}
        & \multicolumn{5}{c}{\textbf{Reasoning-centric}}
        & \multicolumn{3}{c}{\textbf{Average}} \\
        \cmidrule(lr){2-12}
        \cmidrule(lr){13-17}
        \cmidrule(l){18-20}
        \textbf{Model}
        & \shortstack{\textbf{CV}\\\textbf{2D}}
        & \shortstack{\textbf{CV}\\\textbf{3D}}
        & \textbf{PB}
        & {\fontsize{6.2}{7.2}\selectfont\bfseries BLINK}
        & \shortstack{\textbf{RW}\\\textbf{QA}}
        & \textbf{V$^*$}
        & \shortstack{\textbf{HR}\\\textbf{4K}}
        & \shortstack{\textbf{HR}\\\textbf{8K}}
        & \shortstack{\textbf{MME}\\\textbf{-RW}}
        & {\fontsize{6.0}{7.1}\selectfont\bfseries MMT}
        & {\fontsize{6.0}{7.1}\selectfont\bfseries Hallu}
        & {\fontsize{6.1}{7.2}\selectfont\bfseries MMMU}
        & {\fontsize{6.1}{7.2}\selectfont\bfseries MathV}
        & \textbf{CX-R}
        & \textbf{CX-D}
        & \shortstack{\textbf{MM}\\\textbf{Star}}
        & \shortstack{\textbf{Avg}\\\textbf{(P)}}
        & \shortstack{\textbf{Avg}\\\textbf{(R)}}
        & \shortstack{\textbf{Avg}\\\textbf{(All)}} \\
        \midrule
        \multicolumn{20}{@{}l}{\textit{Qwen2.5-VL-7B family}} \\
        Qwen2.5-VL-7B-Instruct & 75.0 & 75.4 & 24.8 & 56.1 & 68.0 & 76.4 & 68.9 & 67.0 & 44.5 & 61.9 & 69.7 & 52.0 & 67.5 & 37.7 & 77.5 & 64.1 & 62.5 & 59.8 & 61.7 \\
        CoVT-7B & 75.2 & 84.1 & 25.8 & 56.0 & 71.0 & \underline{78.0} & 73.0 & 70.0 & 50.0 & 62.2 & 67.1 & 52.0 & 67.4 & 39.0 & 68.0 & 65.0 & 64.8 & 58.3 & 62.7 \\
        \midrule
        \multicolumn{20}{@{}l}{\textit{Qwen3-VL-4B family}} \\
        Qwen3-VL-4B-Thinking & 78.4 & \underline{92.8} & 29.0 & 63.8 & 71.4 & 75.4 & 68.6 & 68.3 & 44.6 & \underline{67.7} & \textbf{74.2} & \textbf{66.6} & 76.2 & 49.8 & 84.2 & 69.3 & 66.7 & 69.2 & 67.5 \\
        Qwen3-VL-4B-Instruct & 77.5 & 91.6 & \textbf{30.3} & 66.4 & 72.0 & 71.2 & 71.8 & 72.3 & 46.3 & 65.5 & 71.0 & 61.6 & 73.3 & 41.7 & 79.2 & 67.9 & 66.9 & 64.7 & 66.2 \\
        \hspace{1em}+ CoVT-4B & 77.9 & 88.8 & 23.7 & 62.2 & \textbf{75.2} & \underline{78.0} & 72.4 & 68.0 & \underline{50.8} & 67.0 & 72.8 & 55.3 & 74.7 & 42.4 & 81.7 & 66.6 & 67.0 & 64.1 & 66.1 \\
        \hspace{1em}+ Vero & \underline{80.9} & 92.6 & \underline{30.2} & \textbf{68.3} & \underline{73.5} & 77.5 & \underline{73.5} & \underline{76.8} & 49.3 & 67.6 & \underline{73.5} & 65.3 & \textbf{78.7} & \textbf{50.7} & \textbf{85.7} & \underline{69.8} & \underline{69.4} & \textbf{70.0} & \underline{69.6} \\
        \rowcolor{comtBg}
        \hspace{1em}\textbf{+ CoMT (SFT + RL)} & \textbf{82.8} & \textbf{92.9} & 29.8 & \underline{66.5} & 72.0 & \textbf{80.6} & \textbf{82.5} & \textbf{78.9} & \textbf{56.9} & \textbf{68.8} & \textbf{74.2} & \underline{65.7} & \underline{77.6} & \underline{49.9} & \underline{85.0} & \textbf{70.7} & \textbf{71.4} & \underline{69.8} & \textbf{70.9} \\
        \rowcolor{green!8}
        $\Delta$ \textit{(vs. Instruct)} & \textcolor{green!55!black}{\textit{+5.3}} & \textcolor{green!55!black}{\textit{+1.3}} & \textcolor{red!65!black}{\textit{-0.5}} & \textcolor{green!55!black}{\textit{+0.1}} & \textit{0.0} & \textcolor{green!55!black}{\textit{+9.4}} & \textcolor{green!55!black}{\textit{+10.7}} & \textcolor{green!55!black}{\textit{+6.6}} & \textcolor{green!55!black}{\textit{+10.6}} & \textcolor{green!55!black}{\textit{+3.3}} & \textcolor{green!55!black}{\textit{+3.2}} & \textcolor{green!55!black}{\textit{+4.1}} & \textcolor{green!55!black}{\textit{+4.3}} & \textcolor{green!55!black}{\textit{+8.2}} & \textcolor{green!55!black}{\textit{+5.8}} & \textcolor{green!55!black}{\textit{+2.8}} & \textcolor{green!55!black}{\textit{+4.5}} & \textcolor{green!55!black}{\textit{+5.1}} & \textcolor{green!55!black}{\textit{+4.7}} \\
        \bottomrule
    \end{tabularx}
    \caption{
    \textbf{Comparison of \ours{} and baseline models across 16 perception-centric and reasoning-centric benchmarks.}
    Vero is our text-only RL baseline. Both models start from Qwen3-VL-4B-Instruct~\cite{bai2025qwen3,yang2025qwen3} and use the same RL data.
    We also report unweighted averages over the 11 perception-centric benchmarks, and the five reasoning-centric benchmarks.}
    \label{tab:main_results}
\end{table*}

%% file: figures/experiments/qualitative_reasoning.tex
\begin{figure*}[t]
    \centering
    \includegraphics[width=0.98\textwidth]{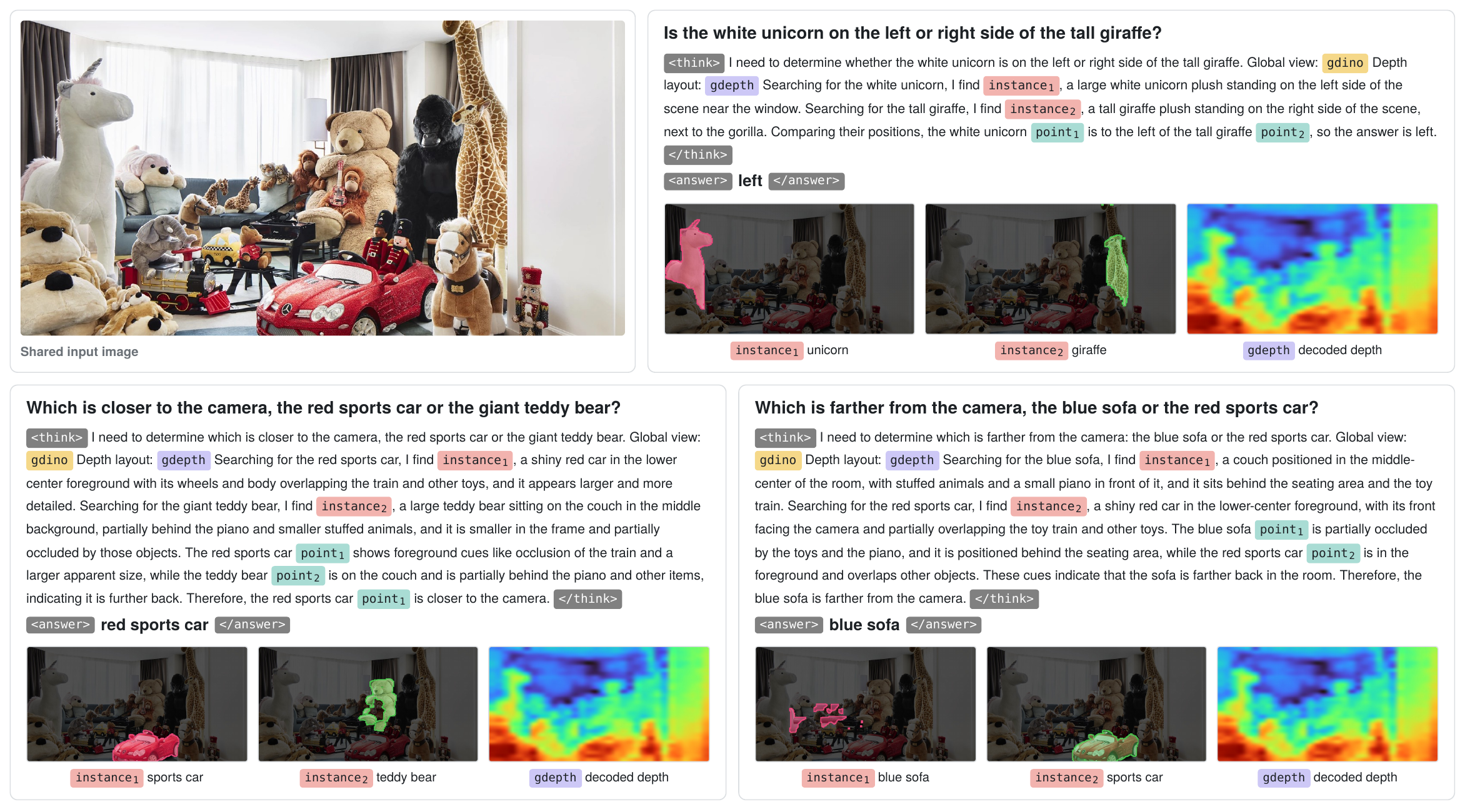}
    \caption{
    \textbf{Prompt-guided visual grounding and free-form reasoning in \ours{}.}
    Given the same image and three different questions, \ours{} adapts both the objects it grounds and the comparisons it makes in free-form text.
    The decoded depth maps remain similar across questions, while the object-level tokens localize the sports car and teddy bear for one comparison and the sofa and sports car for another.
    Each numbered \local{} group grounds one object, and a matching \point{} token refers back to it as the model reasons about their spatial relationship.
    The masks and depth maps below each multimodal reasoning chain are decoded for visualization only.
    }
    \label{fig:experiments:qualitative_reasoning}
\end{figure*}

%% file: sections/04_experiments.tex
\section{Experiments}
\label{sec:exp}

We evaluate whether \ours{} performs well on both perceptual and analytical questions and what its visual tokens encode.
After the setup (Sec.~\ref{sec:exp_setup}), Sec.~\ref{sec:result_performance} compares \ours{} with text-only CoT and latent visual CoT on 16 benchmarks, and Sec.~\ref{sec:result_qualitative} visualizes reasoning chains with their decoded visual tokens.

\subsection{Setup}
\label{sec:exp_setup}

\noindent{\bfseries Training setup.}
\ours{} starts from Qwen3-VL-4B-Instruct~\citep{bai2025qwen3}.
In Stage~1, we fine-tune all language-model parameters on 12,800 interleaved visual and textual reasoning trajectories, and apply the attention bottleneck to a scheduled fraction of the training examples (Appendix~\comtsuppref{app:bottleneck_details}).
In Stage~2, we train on the Vero RL data~\citep{sarch2026vero} for 150 steps, and the loss weight of on-policy distillation decayed for the last 50 steps.
The teacher of on-policy distillation is obtained by Vero on Qwen3-VL-4B-Instruct for 250 steps with the same data, and it also serves as our text-only RL baseline.
Both stages run on 4 NVIDIA RTX A6000 GPUs: Stage~1 takes about 5 hours for 400 steps, and Stage~2 takes 28 hours for its 150 steps.
Appendix~\comtsuppref{app:hyperparameters} lists all hyperparameters.

\input{figures/experiments/comt_vs_covt}

\noindent{\bfseries Evaluation Setting.}
We evaluate \ours{} on 16 benchmarks, which we group by their evaluation focus.
The eleven perception-centric benchmarks emphasize reading fine visual detail: PerceptionBench~\citep{moonshot2026perceptionbench}, CV-Bench 2D and 3D~\citep{tong2024cambrian}, BLINK~\citep{fu2024blink}, RealWorldQA~\citep{xai2024realworldqa}, V$^*$~\citep{wu2024vstar}, HR-Bench 4K and 8K~\citep{wang2025hrbench}, MME-RealWorld~\citep{zhang2025mmerealworld}, MMT-Bench~\citep{ying2024mmtbench} and HallusionBench~\citep{guan2024hallusionbench}.
The five reasoning-centric benchmarks emphasize multi-step reasoning: MMMU~\citep{yue2024mmmu}, MathVista~\citep{lu2024mathvista}, CharXiv reasoning and descriptive~\citep{wang2024charxiv}, and MMStar~\citep{chen2024mmstar}.
The grouping reflects the main focus of each benchmark rather than a strict split; CharXiv descriptive and MMStar, for example, also contain questions that test perception.
We evaluate all models with VLMEvalKit~\citep{duan2024vlmevalkit}, except on PerceptionBench, where we follow its official protocol.
Each baseline uses its recommended sampling settings, and \ours{} samples with temperature 1.0, top-p 0.95 and top-k 20, with up to 16,384 generated tokens.
We report accuracy on every benchmark and the averages over the perception-centric, reasoning-centric and all 16 benchmarks.

\noindent{\bfseries Baselines.}
We compare \ours{} with its base model, Qwen3-VL-4B-Instruct, and with representative models of the text-only CoT and latent visual CoT paradigms.
For text-only CoT, we compare with Qwen3-VL-4B-Thinking and with our own retrained version of Vero~\citep{sarch2026vero}.
We train Vero directly from Qwen3-VL-4B-Instruct with RL for 250 steps, using the answer reward $R_{\mathrm{answer}}$ alone.
Compared with the original recipe, we add dynamic sampling and an output-length penalty, and drop questions that require an LLM judge.
Vero thus serves as a text-only RL baseline that uses the same base model, RL data, GSPO objective and training hyperparameters as CoMT. It has no supervised warm-up and emits no visual tokens, so it receives no visual reward or token-level advantage.
For latent visual CoT, we use CoVT~\citep{qin2025covt}, which aligns continuous visual tokens with DINO, depth and segmentation experts.
We evaluate the released CoVT model on Qwen2.5-VL-7B and a reproduced CoVT model on Qwen3-VL-4B-Instruct based on the released code.

\subsection{Main Results}
\label{sec:result_performance}

\textbf{\ours{} outperforms the baselines} on most of the 16 benchmarks (Table~\ref{tab:main_results}).
It reaches the highest perception-centric average (71.4) and the highest overall average (70.9).
Relative to Qwen3-VL-4B-Instruct, its starting point, \ours{} gains 4.5 points on the perception-centric benchmarks, 5.1 points on the reasoning-centric benchmarks and 4.7 points overall.
Relative to Qwen3-VL-4B-Thinking, which reasons in text, it gains 4.7 points on the perception-centric benchmarks and 3.4 points overall, while its reasoning-centric average stays on par (69.8 vs.\ 69.2).

\noindent \textbf{\ours{} balances latent visual reasoning and text-based reasoning} better than either kind of baseline.
Against latent visual CoT on the same Qwen3-VL-4B backbone, it scores 4.4 points higher than CoVT-4B on the perception-centric benchmarks (71.4 vs.\ 67.0) and 5.7 points higher on the reasoning-centric benchmarks (69.8 vs.\ 64.1).
Against text-based reasoning trained on the same base model and RL data, it scores 2.0 points higher than Vero on the perception-centric benchmarks.
We attribute this balance to the second training stage.
Reinforcement learning rewards \gdepth{} and \local{} tokens only when the answer is correct, so these tokens earn reward only on rollouts that reach the right answer, while on-policy distillation from Vero keeps its textual derivations as strong as those of a text-only reasoning model.

\subsection{Visualizations}
\label{sec:result_qualitative}

\textbf{\ours{} utilizes the visual tokens to carry precise perceptual information} and deriving the final answer through textual and visual reasoning trajectory.
Figure~\ref{fig:experiments:qualitative_reasoning} shows \ours{} reasoning chains for three questions about the same image, one about left and right and two about distance to the camera.
All three chains follow the same pattern: \ours{} first predicts \gdino{} tokens for the scene semantics and \gdepth{} tokens for its depth layout, then attaches \local{} tokens for each object the question names.
Although decoding is optional at inference, we decode the visual tokens to show what they hold: the \local{} masks land on the named objects, the \gdepth{} map separates the objects by depth, and \point{} tokens refer back to the objects being compared.
In the depth questions, it notes that the red sports car overlaps the toy train in the foreground while the teddy bear and the sofa sit behind the piano, and concludes which object is closer.
The \gdepth{} map is nearly identical across questions, whereas the \local{} tokens change with the objects each question asks about.

\noindent\textbf{Compared with CoVT, the visual tokens of \ours{} are better conditioned on the question.}
Figure~\ref{fig:experiments:comt_vs_covt} compares \ours{} with CoVT on two questions (Q1 and Q2) about the same street scene.
CoVT generates its visual tokens through a fixed template, ``Because the segmentation of the image is \ldots, the depth map of the image is \ldots'', and writes the same template for both questions.
Its segmentation tokens decode to nearly identical masks for both questions, covering the building and the street.
CoVT therefore describes the scene as a whole rather than the object each question asks about.
\ours{} instead reasons freely: after a global view from \gdino{} and \gdepth{} tokens, it generates \local{} tokens for the object that the question asks about.
Here, these tokens decode to masks on the white chair in Q1 and the round traffic sign in Q2.
The text that follows continues the reasoning in text space, and in Q1 a \point{} token refers to the chair when deciding which side of the street it is on.

%% file: figures/experiments/comt_vs_covt.tex
\begin{figure*}[t]
    \centering
    \includegraphics[width=0.98\textwidth]{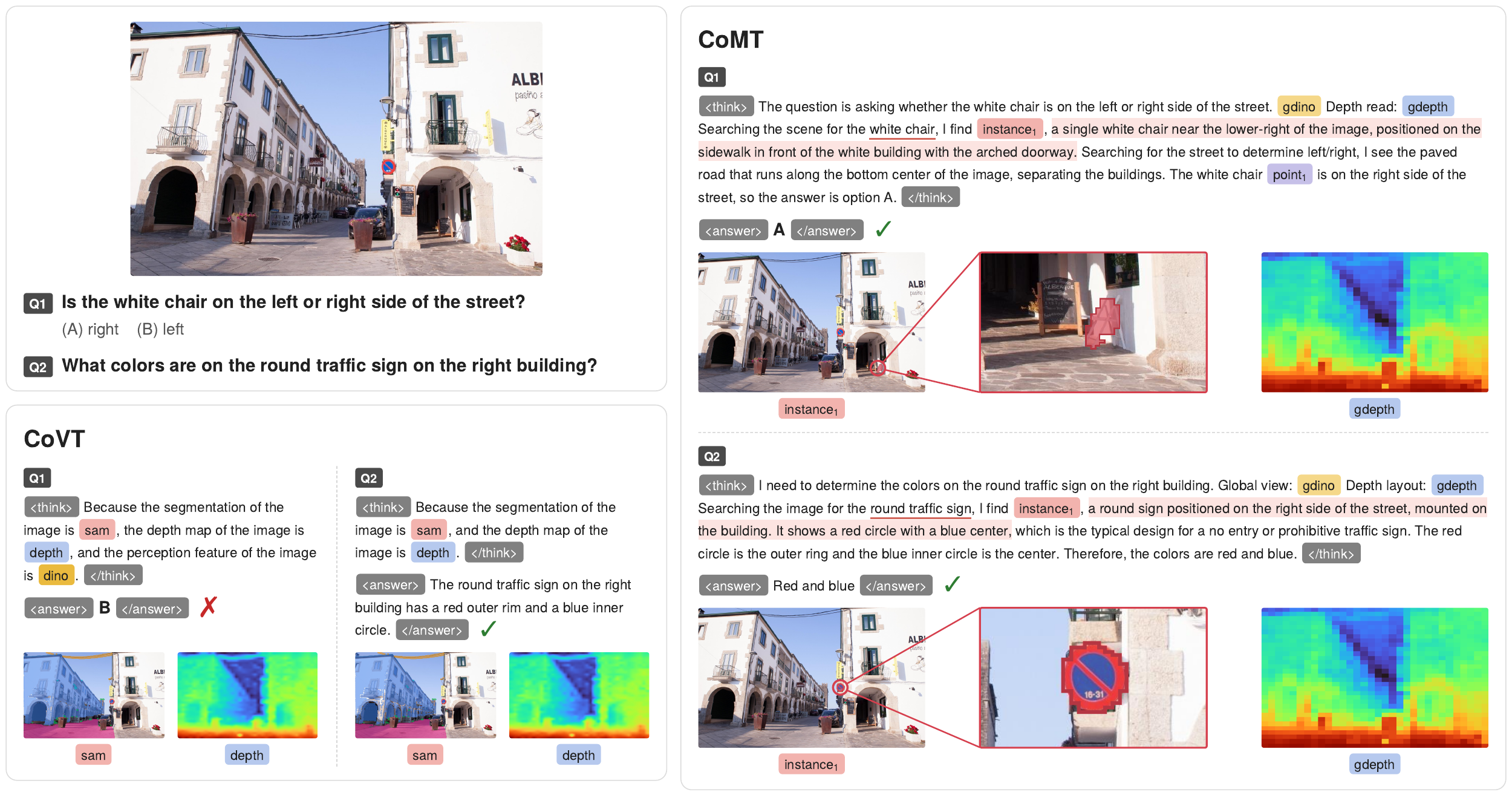}
    \caption{
        \textbf{Compare \ours{} and CoVT on two questions about the same image.}
        CoVT writes the same template for both questions, and its segmentation tokens decode to nearly the same masks, which cover the building and the street.
        \ours{} reasons freely and generates visual tokens where its text calls for them: after it names the white chair (Q1) or the round traffic sign (Q2), the \local{} tokens decode to a mask on that object (circled and enlarged), and the text that follows (shaded) describes the masked object before answering.
    }
    \label{fig:experiments:comt_vs_covt}
\end{figure*}

%% file: sections/05_ablations.tex
\section{Ablations}
\label{sec:ablation}

We ask (1) what visual tokens add over training without them (Sec.~\ref{sec:ablation_tokens}) and (2) what token-level advantage and on-policy distillation add beyond sequence-level reward (Sec.~\ref{sec:ablation_rl}).

\subsection{Visual Tokens Matter for Perception}
\label{sec:ablation_tokens}

To measure the benefit of visual tokens, we train a text-only variant of \ours{} without visual tokens on the same data (Table~\ref{tab:ablation:visual_tokens}).
Both models start from Qwen3-VL-4B-Instruct.
In Stage~1, \ours{} is fine-tuned on data with visual tokens and their losses, while the text-only variant is fine-tuned on the same set of data without the visual tokens.
In Stage~2, both variants are trained for 150 RL steps on the same RL data with on-policy distillation, but the text-only variant uses neither the visual reward nor the token-level advantage.

The results show that, removing the visual tokens leaves the reasoning-centric average almost unchanged, but decreases perception-centric accuracy by 2.0 points on average.
On the HR-Bench sets and CV-Bench 3D, where the answer depends on small objects in a high-resolution image or on their relative depth, the performance drops are largest, up to 3.7 points, indicating the crucial role of these visual tokens.
Visual tokens improve perception without hurting textual reasoning, achieving the balance between perception-centric tasks and reasoning-centric tasks that \ours{} aims for.

\subsection{Effectiveness of Token-level RL}
\label{sec:ablation_rl}

\input{figures/ablations/rl_effectiveness}

\input{tables/ablations/visual_tokens}

During reinforcement learning, \ours{} adds two token-level signals to the sequence-level reward: the token-level advantage credits each group of visual tokens for its decoded quality, and on-policy distillation (OPD) guides the textual reasoning.
To measure their effect, we train variants that drop the token-level advantage, OPD, or both, and a run that keeps only the answer reward.
All runs start from the same Stage-1 checkpoint and share the RL data, dynamic sampling and optimization settings.
We evaluate a checkpoint every 50 steps on the benchmarks of Table~\ref{tab:main_results} except HR-Bench 8K, MMT-Bench, HallusionBench and MMStar, with up to 300 questions each.

\noindent{\bfseries OPD improves text reasoning.}
From step 50 on, the two runs without OPD stay well below the runs with it on the reasoning-centric benchmarks (Figure~\ref{fig:ablation:rl_effectiveness}), reaching 59.7 and 59.9 at step 150 against 62.1 and 67.1.

\noindent{\bfseries The token-level advantage keeps perception improving.}
Without the token-level advantage, accuracy on perception-centric tasks reaches the peaks at step 100 (67.6) and falls down at step 150 (66.6), while \ours{} keeps improving to 71.5.
The sequence-level reward gives the same credit to every visual token in a trajectory.
Once the model has learned to emit visual tokens, the sequence-level signal can no longer give specific guidance on the tokens whose quality is poor.
The token-level advantage credits each group of visual tokens for its own quality, so the model can locate the poorly encoded groups and improve them specifically, which raises the overall quality of visual tokens as training continues.

%% file: figures/ablations/rl_effectiveness.tex
\begin{figure}[t]
    \centering
    \includegraphics[width=\linewidth]{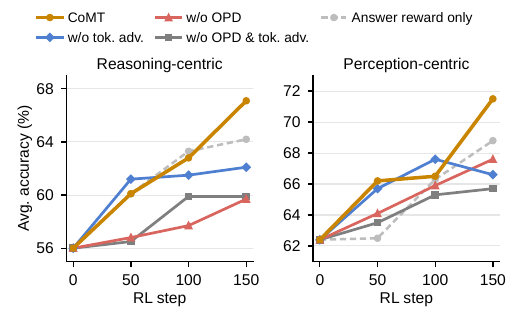}
    \caption{
        \textbf{Effect of token-level advantage and on-policy distillation.}
        Average accuracy on the reasoning-centric and perception-centric benchmarks of the evaluation subset against RL steps.
        \ours{} is trained with the sequence-level reward $R_{\mathrm{answer}}+R_{\mathrm{visual}}$, the token-level advantage (tok.\ adv.) and on-policy distillation (OPD).
        Each ``w/o'' run drops the named signals and keeps the rest, and ``Answer reward only'' keeps only $R_{\mathrm{answer}}$.
    }
    \label{fig:ablation:rl_effectiveness}
\end{figure}

%% file: tables/ablations/visual_tokens.tex
\begin{table}[t]
    \centering
    \footnotesize
    \setlength{\tabcolsep}{2.4pt}
    \begin{tabular}{@{}l ccccc cc cc@{}}
        \toprule
        & \multicolumn{5}{c}{\shortstack{\textbf{Perception-}\\\textbf{centric}}} & \multicolumn{2}{c}{\shortstack{\textbf{Reasoning-}\\\textbf{centric}}} & \multicolumn{2}{c}{\textbf{Average}} \\
        \cmidrule(lr){2-6}\cmidrule(lr){7-8}\cmidrule(l){9-10}
        \textbf{Model} & \shortstack{\textbf{CV}\\\textbf{2D}} & \shortstack{\textbf{CV}\\\textbf{3D}} & \shortstack{\textbf{HR}\\\textbf{4K}} & \shortstack{\textbf{HR}\\\textbf{8K}} & \shortstack{\textbf{MME}\\\textbf{-RW}} & \textbf{CX-R} & \textbf{CX-D} & \shortstack{\textbf{Avg}\\\textbf{(P)}} & \shortstack{\textbf{Avg}\\\textbf{(R)}} \\
        \midrule
        \rowcolor{comtBg}
        \textbf{\ours{}} & \textbf{82.8} & \textbf{92.9} & \textbf{82.5} & \textbf{78.9} & \textbf{56.9} & 49.9 & \textbf{85.0} & \textbf{78.8} & \textbf{67.5} \\
        w/o vis.\ tokens & 82.5 & 90.5 & 78.8 & 75.8 & 56.3 & \textbf{51.6} & 83.2 & 76.8 & 67.4 \\
        \bottomrule
    \end{tabular}
    \caption{
        \textbf{Ablation of visual tokens on five perception-centric and two reasoning-centric benchmarks.}
        \ours{} is compared with a variant trained without visual tokens (Sec.~\ref{sec:ablation_tokens}).
        Avg(P) and Avg(R) average the perception-centric and reasoning-centric benchmarks, respectively.
    }
    \label{tab:ablation:visual_tokens}
\end{table}

%% file: sections/06_conclusion.tex
\section{Conclusions}
\label{sec:conclusion}

In this work, we introduced Chain-of-Multimodal-Thought (\ours{}), which interleaves free-form textual reasoning with continuous visual tokens in a single reasoning chain.
Trained with a supervised warm-up from frozen vision experts and reinforcement learning for multimodal reasoning, \ours{} improves perceptual reasoning across 16 benchmarks while preserving the analytical strengths of textual CoT. 
These results suggest that latent visual and textual reasoning can be combined in one chain without trading one for the other.

%% file: sections/07_ai_use_statement.tex
\section*{LLM Usage Statement}
ChatGPT and Claude were used to assist with language editing of manuscript text and figure captions, as well as LaTeX formatting and template preparation.
The authors remain responsible for the accuracy and integrity of all submitted content.

%% file: sections/08_appendix.tex
\providecommand{\apptodo}[1]{{\color{red}[TODO: #1]}}

\section{Visual Tokens and Warm-up Objective}
\label{app:sft_losses}

In this section, we provide the implementation details of \ours{}.
\ours{} shares a similar visual-token design with CoVT~\citep{qin2025covt} and revises it to separate global tokens from \local{} tokens.
App.~\ref{app:token_design} describes how and why each type of token is designed.

\subsection{Token Design Overview}
\label{app:token_design}

\begin{table*}[t]
    \centering
    \tablestyle
    \newcommand{\tk}[1]{\texttt{<#1>}}
    \begin{tabular}{@{}l l l@{}}
        \toprule
        \textbf{Group} & \textbf{Token sequence} & \textbf{Emitted} \\
        \midrule
        \gdino{} & \tk{gdino\_start} \tk{gdino\_pad\_1} \ldots{} \tk{gdino\_pad\_16} \tk{gdino\_end} & once per image \\
        \gdepth{} & \tk{gdepth\_start} \tk{gdepth\_pad}$\times$4 \tk{gdepth\_end} & once per natural image \\
        \local{} & \tk{instance\_start} \tk{instance\_pad}$\times$4 \tk{instance\_end} & once per grounded object \\
         & \tk{instance\_start} \tk{instance\_pad}$\times$4 \tk{instance\_empty} & when the object is not found \\
        \point{} & \tk{point} \tk{point\_end} & to revisit an earlier object \\
        \bottomrule
    \end{tabular}
    \caption{\textbf{Token sequence of each group.}
        A \point{} token carries no visual tokens and refers to an earlier \local{} group.}
    \label{tab:app_tokens}
\end{table*}

Table~\ref{tab:app_tokens} lists the token sequence of each group and when it is emitted.
Each visual token group (group for short) follows the pattern \texttt{<$m$\_start>} \texttt{<$m$\_pad>}\,\ldots\,\texttt{<$m$\_pad>} \texttt{<$m$\_end>}.
The \gdino{} tokens carry the global DINOv2 feature, which is too complex to decode from only four tokens, so the group uses 16 pad tokens, each a separate token.
The \local{} group has two endings, \texttt{<instance\_end>} for a correct grounding and \localempty{} when the object cannot be found.
With a single ending, the model hallucinated objects while grounding, which hurt its hallucination performance, as shown in Figure~\ref{fig:appendix:empty_token}.
The \point{} token refers back to an object that already has a mask, so that each object is grounded by a single \local{} group.
The masks of different \local{} groups then barely overlap, which lets the grounding loss match them to object masks by IoU.

\ours{} uses the last-layer hidden states at the pad tokens as visual features.
Once a start token is generated, the pad tokens of its group are filled in directly.
The end token of a \gdino{} or \gdepth{} group and the closing token of a \point{} are filled in as well.
The pad tokens are excluded from the cross-entropy loss.
The decoder heads read these hidden states in the same forward pass, and the hidden states are never written back into the input sequence.
The new token embeddings are initialized to the mean of the existing embeddings plus Gaussian noise and rescaled to their median norm, and the \point{} embedding is initialized from the mean embedding of a short description of its role.

\subsection{\texorpdfstring{\gdino{}}{gdino} Tokens}
\label{app:global_spans}

\input{figures/appendix/gdino_token_alignment}

The \gdino{} tokens are decoded into a dense DINOv2 feature field of the whole image (Figure~\ref{fig:appendix:gdino_alignment}).
Let $H_{\mathrm{gdino}}\in\mathbb{R}^{16\times d}$ denote the last-layer hidden states of the 16 \gdino{} pad tokens.
The head $g_{\mathrm{gdino}}$ first RMS-normalizes $H_{\mathrm{gdino}}$ and projects it to width 256.
A grid of $37\times37$ fixed 2D sinusoidal queries then cross-attends to the projected tokens through two layers with four heads, and a final linear layer maps each query to 1024 dimensions.
This gives the predicted field $\hat F=g_{\mathrm{gdino}}(H_{\mathrm{gdino}})\in\mathbb{R}^{37\times37\times1024}$.
The target $F$ is the patch field of DINOv2 ViT-L~\citep{oquab2024dinov2} with registers~\citep{darcet2024registers}, computed at 518 pixels.
The \gdino{} tokens are aligned via a loss on the mean and the residual of the field:
\begin{equation}
\begin{aligned}
    \mathcal{L}_{\mathrm{gdino}}={}&\tfrac{1}{2}\bigl(1-\cos(\hat\mu,\mu)\bigr)\\
    &+\Bigl(1-\tfrac{1}{|P|}\textstyle\sum_{p\in P}\cos\bigl(\hat R_p,R_p\bigr)\Bigr),
\end{aligned}
\label{eq:app_gdino}
\end{equation}
where $P$ denotes the set of $37\times37$ patches, $\mu$ denotes the mean of $F$ over $P$, and $R_p=F_p-\mu$ denotes the residual at patch $p$, with $\hat\mu$ and $\hat R_p$ defined in the same way for $\hat F$.

\subsection{\texorpdfstring{\gdepth{}}{gdepth} Tokens}
\label{app:gdepth_tokens}

\input{figures/appendix/gdepth_token_alignment}

The \gdepth{} tokens are decoded into a relative depth map of the whole image (Figure~\ref{fig:appendix:gdepth_alignment}).
Let $h_j\in\mathbb{R}^{d}$ denote the last-layer hidden state of the $j$-th \gdepth{} pad token, $j\in\{1,\dots,4\}$.
Each token is paired with an intermediate layer $\ell_j$ of Depth Anything V2 ViT-L~\citep{yang2024depthanythingv2}, whose features are $F_j\in\mathbb{R}^{37\times37\times1024}$.
A linear head maps $h_j$ to a query $z_j\in\mathbb{R}^{1024}$, and the response map of the token is
\begin{equation}
    S_j(x,y)=\cos\bigl(F_j(x,y),\,z_j\bigr).
\end{equation}
The four response maps are resized and averaged, and a learned global scale and shift turn the average into a $32\times32$ relative depth map $\hat D$.
Let $D$ denote the Depth Anything V2 depth map of the image.
The \gdepth{} tokens are aligned via
\begin{equation}
\begin{aligned}
    \mathcal{L}_{\mathrm{gdepth}}={}&\mathrm{SmoothL1}(\hat D,D)\\
    &+\lambda_{\nabla}\,\mathcal{L}_{\nabla}(\hat D,D)+\lambda_{\mathrm{ord}}\,\mathcal{L}_{\mathrm{ord}}(\hat D,D),
\end{aligned}
\end{equation}
where $\mathcal{L}_{\nabla}$ denotes an L1 loss on image gradients and $\mathcal{L}_{\mathrm{ord}}$ denotes a hinge loss on the depth order of $N_{\mathrm{ord}}$ randomly sampled pixel pairs.

\subsection{\texorpdfstring{\local{}}{instance} Tokens}
\label{app:local_spans}

\input{figures/appendix/instance_token_alignment}
\input{figures/appendix/empty_token}

Each \local{} group refers to one object, and its target mask is matched to the group by order of appearance (Figure~\ref{fig:appendix:instance_alignment}).
Let $\bar h\in\mathbb{R}^{d}$ denote the mean of the last-layer hidden states of the four \local{} pad tokens.
Three heads read $\bar h$ and predict the mask, the depth and the appearance of the object.

\noindent{\bfseries Mask.}
A two-layer MLP projects $\bar h$ to a 256-dimensional visual prompt for the frozen SAM~3 mask decoder~\citep{carion2026sam3}, which runs on the image encoded at 256 pixels.
Let $\hat M\in\mathbb{R}^{256\times256}$ denote the predicted mask logits and $M$ the SAM~3 instance mask of the object.
The mask is aligned via
\begin{equation}
    \mathcal{L}_{\mathrm{mask}}=\mathrm{BCE}(\hat M,M)+\mathrm{Dice}(\hat M,M).
\end{equation}

\noindent{\bfseries Object depth.}
A linear head predicts the depth $\hat d_o$ of each grounded object $o$.
Its target $d_o$ is the rank-normalized median Depth Anything V2 depth inside the object's mask.
When an image contains two or more grounded objects, a pairwise hinge loss orders their predicted depths:
\begin{equation}
    \mathcal{L}_{\mathrm{odepth}}=\frac{1}{|\Pi|}\sum_{(o,o')\in\Pi}\max\bigl(0,\,m_{\mathrm{d}}-(\hat d_o-\hat d_{o'})\bigr),
\end{equation}
where $\Pi$ denotes the set of object pairs in the image with $d_o>d_{o'}$ and $m_{\mathrm{d}}$ is the margin.

\noindent{\bfseries Object appearance.}
A second linear head predicts a 1024-dimensional descriptor $\hat e_o$ of the object.
Its target $e_o$ is the DINOv2 descriptor of the object, and the head is trained with an InfoNCE loss:
\begin{equation}
    \mathcal{L}_{\mathrm{odino}}=-\log\frac{\phi(e_o)}{\phi(e_o)+\sum_{n\in\mathcal{N}}\phi(n)},
\end{equation}
where $\phi(x)=\exp\bigl(\cos(\hat e_o,x)/\tau_{\mathrm{nce}}\bigr)$ with temperature $\tau_{\mathrm{nce}}$, and the negatives $\mathcal{N}$ are the descriptors of the other objects in the image and a queue of $N_{\mathrm{q}}$ earlier descriptors.

\noindent{\bfseries Absent objects.}
For a group that ends without finding its object, a cosine loss pulls $\bar h$ toward a learned null vector $v_{\varnothing}$:
\begin{equation}
    \mathcal{L}_{\mathrm{empty}}=1-\cos\bigl(\bar h,\,v_{\varnothing}\bigr).
\end{equation}

\subsection{\texorpdfstring{\point{}}{point} Tokens}
\label{app:point_tokens}

A \point{} token carries no visual tokens and refers back to an earlier \local{} group.
Let $h_{\mathrm{pt}}$ denote the last-layer hidden state at a \point{} token and $\bar h_{\mathrm{ref}}$ the mean hidden state of the \local{} group it refers to.
A two-layer MLP $g_{\mathrm{pt}}$ maps $h_{\mathrm{pt}}$ toward $\bar h_{\mathrm{ref}}$:
\begin{equation}
    \mathcal{L}_{\mathrm{pt}}=1-\cos\bigl(g_{\mathrm{pt}}(h_{\mathrm{pt}}),\,\mathrm{sg}(\bar h_{\mathrm{ref}})\bigr),
\end{equation}
where $\mathrm{sg}$ denotes the stop-gradient, so $\bar h_{\mathrm{ref}}$ receives no gradient from this loss.

\subsection{Warm-up Objective}
\label{app:sft_objective}

With all terms written out, the warm-up objective of Eq.~\comtmainref{eq:sft_objective} is $\mathcal{L}_{\mathrm{SFT}}=\mathcal{L}_{\mathrm{CE}}+\mathcal{L}_{\mathrm{align}}$, with the visual token alignment loss
\begin{equation}
\begin{aligned}
    \mathcal{L}_{\mathrm{align}}={}&\lambda_{\mathrm{gdino}}\mathcal{L}_{\mathrm{gdino}}+\lambda_{\mathrm{gdepth}}\mathcal{L}_{\mathrm{gdepth}}\\
    &+\lambda_{\mathrm{mask}}\mathcal{L}_{\mathrm{mask}}+\lambda_{\mathrm{odepth}}\mathcal{L}_{\mathrm{odepth}}\\
    &+\lambda_{\mathrm{odino}}\mathcal{L}_{\mathrm{odino}}+\lambda_{\mathrm{empty}}\mathcal{L}_{\mathrm{empty}}\\
    &+\lambda_{\mathrm{pt}}\mathcal{L}_{\mathrm{pt}}.
\end{aligned}
\label{eq:app_align}
\end{equation}
The weights $\lambda$ are listed in Table~\ref{tab:training_details}.
Each term is averaged over the groups or objects for which it is defined and is zero on examples without them.
$\mathcal{L}_{\mathrm{CE}}$ excludes the visual tokens inside each group and the closing token of a \point{}, which are fixed once the group or \point{} starts.
It keeps all start and end tokens and \point{}, so the model learns when to open and how to close a group.

\section{Attention Bottleneck}
\label{app:bottleneck_details}

\input{figures/appendix/bottleneck_mask}

On a bottlenecked example, a hard attention mask (Figure~\ref{fig:appendix:bottleneck_mask}) allows only the image tokens and the visual tokens inside \gdino{}, \gdepth{} and \local{} groups to attend to image tokens.
All other tokens, including text, start and end tokens and \point{}, can reach the image only through these visual tokens.
Each training example is bottlenecked independently with probability $p$.
The probability is $p=0$ for the first $T_0$ warm-up steps, then rises linearly from $p_{\min}$ to $p_{\max}$ at step $T_{\mathrm{peak}}$ and falls linearly back to $p_{\min}$ at the last step (Table~\ref{tab:training_details}).

\section{Training Data}
\label{app:data}

\subsection{Warm-up Data}
\label{app:data_sft}

The warm-up mixture contains 12,800 trajectories in 13 task families (Table~\ref{tab:app_sft_mix}).
Natural images and questions come from GQA~\citep{hudson2019gqa}, TallyQA~\citep{acharya2019tallyqa}, Omni3D~\citep{brazil2023omni3d}, Hypersim~\citep{roberts2021hypersim}, ADE20K~\citep{zhou2017ade20k} and LLaVA-CoT~\citep{xu2024llavacot}, and charts and documents from ChartQA~\citep{masry2022chartqa}, DocVQA~\citep{mathew2021docvqa}, FigureQA~\citep{kahou2018figureqa}, MapQA~\citep{chang2022mapqa} and ECD~\citep{yang2025ecd}.
Absence examples teach the model to close an \local{} group with \localempty{} when the object is not in the image, and two-image examples teach it to emit the visual token groups of each image.
Every natural image has a \gdepth{} group after its \gdino{} group, while chart and document images keep only their \gdino{} group.

\begin{table}[t]
    \centering
    \tablestyle
    \begin{tabular}{@{}lr@{}}
        \toprule
        \textbf{Task family} & \textbf{Examples} \\
        \midrule
        \multicolumn{2}{@{}l}{\textit{Stage 1: warm-up trajectories}} \\
        Counting & 2,400 \\
        Spatial relations & 1,600 \\
        General VQA & 1,300 \\
        High-count counting (TallyQA) & 1,100 \\
        Charts and documents & 1,000 \\
        3D spatial relations (Omni3D) & 1,000 \\
        Depth & 900 \\
        Object absence & 800 \\
        3D depth (Omni3D) & 800 \\
        Two-image comparison & 600 \\
        Charts and documents, no instance tokens & 600 \\
        Object comparison & 400 \\
        Segmentation & 300 \\
        Total & 12,800 \\
        \midrule
        \multicolumn{2}{@{}l}{\textit{Stage 2: RL questions}} \\
        Counting, grounding and search & 13,867 \\
        Knowledge and recognition & 10,869 \\
        Spatial reasoning and actions & 10,191 \\
        Charts and OCR & 10,000 \\
        STEM (math) & 9,999 \\
        Captioning and instruction following & 1,364 \\
        Total & 56,290 \\
        \bottomrule
    \end{tabular}
    \caption{\textbf{Training data of both stages by task family.}}
    \label{tab:app_sft_mix}
\end{table}

\input{figures/appendix/sft_data_pipeline}

The trajectories are built in four steps (Sec.~\comtmainref{sec:method_sft}), illustrated in Figure~\ref{fig:appendix:sft_data}.
First, Qwen3-VL-32B-Thinking~\citep{bai2025qwen3} writes a reasoning chain for each question.
Second, a proprietary LLM extracts from each chain the objects that must be grounded, and SAM~3 segments each object into instance masks.
Third, the masks are drawn on the image as numbered Set-of-Mark labels~\citep{yang2023setofmark}, and a proprietary LLM reads the labeled image and rewrites the chain with one \local{} group for each object it refers to, so that each group corresponds to the mask of the object it names.
Fourth, a validator checks that the \local{} groups, object names and masks match one to one in order, that no two masks duplicate each other, and that the \gdino{} group precedes all \local{} groups.
A chain that fails is repaired once by a proprietary LLM and checked again.
If it fails again, its rule-based version is kept.
Each grounded object receives one SAM~3 mask, and its depth and DINOv2 targets are computed inside that mask.

\subsection{RL Data}
\label{app:data_rl}

Stage~2 uses the Vero RL data~\citep{sarch2026vero}, from which we remove every question that needs an LLM judge.
The remaining 56,290 questions span six domains (Table~\ref{tab:app_sft_mix}).
We sample the captioning and instruction-following domain at half the weight of the others.
The prompt is the Vero system prompt, which asks for reasoning inside \texttt{<think>}\ldots\texttt{</think>} followed by an answer inside \texttt{<answer>}\ldots\texttt{</answer>}, with exactly one \texttt{\textbackslash boxed\{\}} for the answer.

\section{Reinforcement Learning Details}
\label{app:training_details}

\subsection{Policy Objective}
\label{app:rl_objective}

We optimize the policy with the token-level form of GSPO~\citep{zheng2025gspo}.
For each prompt we sample $G$ responses $\{y_i\}$ from the old policy and compute the sequence-level importance ratio and its token-level form, following GSPO~\citep{zheng2025gspo},
\begin{equation}
\begin{aligned}
    s_i&=\exp\Bigl(\frac{1}{|y_i|}\sum_t\log\frac{\pi_\theta(y_{i,t}\mid\cdot)}{\pi_{\mathrm{old}}(y_{i,t}\mid\cdot)}\Bigr),\\
    s_{i,t}&=\mathrm{sg}[s_i]\,\frac{\pi_\theta(y_{i,t}\mid\cdot)}{\mathrm{sg}[\pi_\theta(y_{i,t}\mid\cdot)]}.
\end{aligned}
\end{equation}
The objective follows the clipped surrogate of GSPO~\citep{zheng2025gspo},
\begin{equation}
\begin{aligned}
    \mathcal{J}(\theta)&=\mathbb{E}\Bigl[\frac{1}{G}\sum_{i=1}^{G}\frac{1}{|y_i|}\sum_{t}\psi_{i,t}\Bigr]-\gamma\,\mathcal{L}_{\mathrm{OPD}},\\
    \psi_{i,t}&=\min\bigl(s_{i,t}A_{i,t},\,\bar s_{i,t}A_{i,t}\bigr),
\end{aligned}
\end{equation}
where $\bar s_{i,t}=\mathrm{clip}(s_{i,t},\,1-\epsilon_{\mathrm{l}},\,1+\epsilon_{\mathrm{h}})$ with lower and upper clip ranges $\epsilon_{\mathrm{l}}$ and $\epsilon_{\mathrm{h}}$.
The sequence-level reward $R=R_{\mathrm{answer}}+R_{\mathrm{visual}}$ of Sec.~\comtmainref{sec:method_rl} sums the answer reward (App.~\ref{app:answer_reward}) and the visual reward (App.~\ref{app:grounding_objectives}).
The advantage combines the group-normalized $R_i$ with the token-level advantage of Eq.~\comtmainref{eq:span_advantage} (App.~\ref{app:dense_guidance}):
\begin{equation}
    A_{i,t}=\frac{R_i-\mathrm{mean}_j R_j}{\mathrm{std}_j R_j}+\beta\,\mathrm{clip}(\tilde q_{i,t},-1,1),
    \label{eq:app_advantage}
\end{equation}
where $\tilde q_{i,t}$ is the normalized quality of the visual token group that starts at token $t$, and $\tilde q_{i,t}=0$ at all other tokens.
A constant of $10^{-6}$ is added to each standard deviation.
There is no KL penalty toward the initial policy and no entropy bonus.
$\mathcal{L}_{\mathrm{OPD}}$ (App.~\ref{app:opd}) is the only KL term.
Tokens that are filled in directly (App.~\ref{app:token_design}) are excluded from the loss and from the ratio $s_i$.

\noindent{\bfseries Dynamic sampling.}
Following DAPO~\citep{yu2025dapo}, we keep a prompt if the accuracy of its rollouts varies.
In addition, up to a fraction $\rho$ of the kept prompts may be prompts whose rollouts are all correct but differ in which visual token groups they emit, so the token-level advantage still has a signal.
We draw batches of $N_{\mathrm{draw}}$ prompts until $N_{\mathrm{keep}}$ prompts are kept.
The visual reward is computed only for the kept prompts.

\subsection{Answer Reward}
\label{app:answer_reward}

The answer reward, adapted from Vero~\citep{sarch2026vero}, combines correctness $a$, format $f$ and a length penalty $\ell$:
\begin{equation}
    R_{\mathrm{answer}}=w_a\,a+w_f\,f-\ell .
\end{equation}
The format score is $f=1$ for a well-formed \texttt{<think>}\ldots\texttt{</think>}\texttt{<answer>}\ldots\texttt{</answer>} response with a single \texttt{\textbackslash boxed\{\}}, $f=0.5$ for a missing or duplicated \texttt{\textbackslash boxed\{\}}, and $f=0$ otherwise.
A response with $f=0$ also has $a=0$, with one exception.
Visual tokens are removed before scoring, and a response whose only violation is emitting them after \texttt{</think>} receives $f=0$ but keeps its correctness $a$.
For a response of $L$ tokens, the length penalty is
\begin{equation}
    \ell=\min\Bigl(1,\frac{\max(0,\,L-B)}{L_{\mathrm{ramp}}}\Bigr),
\end{equation}
with budget $B=B_{\mathrm{long}}$ for math and chart questions and $B=B_{\mathrm{short}}$ otherwise.
A response that reaches the maximum response length or is stopped early for repeating itself receives a reward of $r_{\mathrm{trunc}}$.

\subsection{Visual Reward}
\label{app:grounding_objectives}

The visual reward of Eq.~\comtmainref{eq:ground_reward} has one term per token type and a penalty.
The correctness $a$ can be fractional, for example in box matching.
Let $c=1$ if $a=1$ and $c=0$ otherwise.
Let $\nu=1$ for questions on natural images and $\nu=0$ for math and chart questions.
Each term consists of a presence reward and a quality bonus.
The quality bonus decodes the visual tokens with the Stage-1 heads of App.~\ref{app:token_design}, maps the agreement with the vision expert to a quality $q\in[0,1]$ through the linear ramp over an interval $\mathcal{I}=[\text{low},\text{high}]$,
\begin{equation}
    \mathrm{ramp}(x;\,\mathcal{I})=\min\Bigl(1,\max\Bigl(0,\frac{x-\text{low}}{\text{high}-\text{low}}\Bigr)\Bigr),
\end{equation}
and is given only to complete, well-formatted responses.

\noindent{\bfseries\gdino{} tokens.}
$R_{\mathrm{gdino}}$ is triggered for every question:
\begin{equation}
    R_{\mathrm{gdino}}=w_{\mathrm{g}}\,g+w_{\mathrm{g}}^{q}\,g\,c\,q_{\mathrm{gdino}},
\end{equation}
where $g$ is the fraction of images that have a \gdino{} group and $q_{\mathrm{gdino}}=\mathrm{ramp}(\cos_{\mathrm{res}};\mathcal{I}_{\mathrm{g}})$, with $\cos_{\mathrm{res}}$ the residual cosine similarity of the decoded field to DINOv2 (second term of Eq.~\ref{eq:app_gdino}).

\noindent{\bfseries\gdepth{} tokens.}
$R_{\mathrm{gdepth}}$ is only triggered for natural-image questions with a correct answer:
\begin{equation}
    R_{\mathrm{gdepth}}=c\,\nu\,\bigl(w_{\mathrm{d}}\,g_{\mathrm{d}}+w_{\mathrm{d}}^{q}\,g_{\mathrm{d}}\,q_{\mathrm{gdepth}}\bigr),
\end{equation}
where $g_{\mathrm{d}}$ is the fraction of images that have a \gdepth{} group and $q_{\mathrm{gdepth}}=\mathrm{ramp}(r;\mathcal{I}_{\mathrm{d}})$, with $r$ the Pearson correlation between the decoded depth map (App.~\ref{app:gdepth_tokens}) and the Depth Anything V2 depth map.

\noindent{\bfseries\local{} tokens.}
$R_{\mathrm{instance}}$ is only triggered for natural-image questions with a correct answer.
The targets are the objects the question asks about.
The reward goes to \local{} groups that correctly locate a target and match the object named in their own sentence.
The reward is computed as follows.
First, a proprietary LLM reads the reasoning, finds the object that each \local{} group refers to, matches these objects to the targets and scores the relevance $\kappa\in[0,1]$ of each object to the question.
Then, SAM~3 searches the image for each object and keeps up to $N_{\mathrm{inst}}$ instances with confidence at least $u_{\mathrm{det}}$.
With these matches, the reward is
\begin{equation}
    R_{\mathrm{instance}}=c\,\nu\,\bigl(w_{\mathrm{s}}\,E+w_{\mathrm{s}}^{q}\,E\,\bar q_{\mathrm{instance}}+w_{\mathrm{pt}}\,e_{\mathrm{pt}}\bigr).
\end{equation}
Here $E$ measures how well the grounded groups cover the targets with small, relevant objects, $\bar q_{\mathrm{instance}}$ measures how well the decoded tokens match the vision experts, and $e_{\mathrm{pt}}$ measures whether the reasoning refers back to a grounded target.

The evidence $E=\tfrac12(E_{\mathrm{obj}}+E_{\mathrm{cov}})$ averages an object score and a coverage score.
The object score is
\begin{equation}
    E_{\mathrm{obj}}=\frac{1}{|\mathcal{G}|}\sum_{k\in\mathcal{G}}\sigma_k\,\zeta_k\,\kappa_k,
\end{equation}
where $\mathcal{G}$ is the set of grounded groups.
A group is grounded if it takes an instance whose IoU with every instance taken by an earlier group is at most $\theta_{\mathrm{dup}}$.
When no group is grounded, $E_{\mathrm{obj}}=0$ and $\bar q_{\mathrm{instance}}=0$.
For a grounded group $k$, $\sigma_k=1-\mathrm{ramp}(\alpha_k;\mathcal{I}_{\mathrm{area}})$ lowers the credit for instances with a large area fraction $\alpha_k$ and $\zeta_k=1-\eta\,u_k$ slightly lowers it for easy instances with a high SAM~3 confidence $u_k$.
The coverage score $E_{\mathrm{cov}}$ is the fraction of targets that have a grounded group or a confirmed empty grounding.
An empty grounding is a group that ends with \localempty{}.
It is confirmed when SAM~3 does not find its object even at a lower threshold $u_{\mathrm{unc}}$.
Specifically, on counting questions, the counted target is covered only with $\min(n,N_{\mathrm{cnt}})$ grounded groups for a ground-truth count $n$.
The quality $\bar q_{\mathrm{instance}}$ is calculated as
\begin{equation}
\begin{aligned}
    \bar q_{\mathrm{instance}}=\frac{1}{2|\mathcal{G}|}\sum_{k\in\mathcal{G}}\bigl(&\mathrm{ramp}(\mathrm{IoU}_k;\mathcal{I}_{\mathrm{iou}})\\
    &+\mathrm{ramp}(\cos_k;\mathcal{I}_{\cos})\bigr),
\end{aligned}
\end{equation}
where $\mathrm{IoU}_k$ compares the decoded mask with the SAM~3 mask and $\cos_k$ compares the decoded descriptor with the DINOv2 descriptor of the object (App.~\ref{app:local_spans}).
Finally, $e_{\mathrm{pt}}=1$ if a \point{} refers back to a grounded group of a target, and $e_{\mathrm{pt}}=0$ otherwise.

\noindent{\bfseries Penalty.}
The penalty applies regardless of the answer:
\begin{equation}
    R_{\mathrm{penalty}}=w_{\mathrm{pen}}\,\min(J,J_{\max}),
\end{equation}
where $J$ counts the \local{} groups whose object SAM~3 cannot find even at $u_{\mathrm{unc}}$, the \local{} groups whose instances are all taken by earlier groups, the empty groundings whose object SAM~3 does find, the \point{} tokens that refer to groups of non-target objects and the extra global groups.
A group whose object SAM~3 finds only with a confidence between $u_{\mathrm{unc}}$ and $u_{\mathrm{det}}$ is neither credited nor penalized.
Since $w_{\mathrm{pen}}J_{\max}$ exceeds the largest possible positive visual reward, emitting many low-quality groups scores below emitting none.

\subsection{Token-Level Advantage}
\label{app:dense_guidance}

The token-level advantage of Eq.~\comtmainref{eq:span_advantage} credits each visual token group at its start token.
This credit does not depend on the correctness of the answer.
During the old-policy pass, the Stage-1 heads decode every group without gradients and score it with the measures of the visual reward (App.~\ref{app:grounding_objectives}):
\begin{equation}
    q=\begin{cases}
        q_{\mathrm{gdino}} & \text{\gdino{}},\\
        \nu\,q_{\mathrm{gdepth}} & \text{\gdepth{}},\\
        \nu\,q_{\mathrm{instance}} & \text{\local{}},
    \end{cases}
\end{equation}
where $\nu$ removes the \gdepth{} and \local{} credit on math and chart questions (App.~\ref{app:grounding_objectives}).
For an \local{} group, $q_{\mathrm{instance}}$ depends on three cases.
If the group grounds its object, it receives $q_{\mathrm{instance}}=\tfrac12\bigl(1+\mathrm{ramp}(\mathrm{IoU};\mathcal{I}_{\mathrm{iou}})\bigr)$, where IoU compares its decoded mask with the matched SAM~3 instance.
If its object cannot be found in the image or was already grounded by an earlier group, it receives $q_{\mathrm{instance}}=-1$.
If it ends with \localempty{}, it receives no score and is left out of the normalization.
The scores are normalized over the finished rollouts of the same prompt, separately for each group type $m$:
\begin{equation}
    \tilde q=\frac{q-\mathrm{mean}_m\,q}{\mathrm{std}_m\,q}.
\end{equation}
$\tilde q=0$ when all scores of a group type are equal.
$\tilde q$ then enters the advantage of Eq.~\ref{eq:app_advantage}.
The heads keep training during RL with the alignment loss $\mathcal{L}_{\mathrm{align}}$ of Eq.~\ref{eq:app_align} at a coefficient $\lambda_{\mathrm{head}}$, using targets from the visual reward pipeline.
These losses update only the heads and do not reach the language model.

\input{tables/appendix/training_configuration}
\input{tables/appendix/latent_cot_comparison}

\subsection{On-Policy Distillation}
\label{app:opd}

The teacher is the Vero baseline of Sec.~\comtmainref{sec:exp_setup}.
It receives the same image and prompt as the student and scores the student's own response token by token.
The visual tokens stay in the teacher's input, so both models see the same sequence.
$\mathcal{L}_{\mathrm{OPD}}$ is applied to math and chart questions.
On these responses it covers the text tokens after the sentence that contains the last global visual token group.
Sentences that contain visual tokens are excluded.
Responses without a global group receive no distillation.
In Eq.~\comtmainref{eq:opd}, $\mathcal{T}$ is the set of text tokens selected in this way.
The coefficient $\gamma$ stays at $\gamma_0$ and then decays linearly to $\gamma_{\mathrm{end}}$ over the last $T_{\gamma}$ steps.

\section{Hyperparameters}
\label{app:hyperparameters}

Table~\ref{tab:training_details} lists the hyperparameters of both stages, including the value of every symbol used in this appendix.
The Vero baseline uses the Stage-2 settings for 250 steps with $R_{\mathrm{answer}}$ only.

\section{Evaluation Details}
\label{app:eval}

All models are evaluated with VLMEvalKit on the full benchmark sets, with a single sampled run per model.
PerceptionBench is the exception (App.~\ref{app:eval_data}).

\subsection{Models}
\label{app:baselines}

Table~\ref{tab:app_decoding} lists the decoding settings and system prompt of each model.
\ours{} and Vero read the final answer from the single \texttt{\textbackslash boxed\{\}} inside the answer block, and \ours{} fills in the pad tokens as in RL (App.~\ref{app:token_design}) without using the decoder heads.

\input{tables/appendix/eval_decoding}

\noindent{\bfseries Baselines.}\nopagebreak
\begin{itemize}[leftmargin=*,itemsep=1pt,topsep=2pt,beginpenalty=10000]
    \item \textbf{Vero.} Trained as described in Sec.~\comtmainref{sec:exp_setup}. It differs from the released Vero models, which use larger backbones.
    \item \textbf{CoVT-4B.} We reproduce CoVT on Qwen3-VL-4B-Instruct with the released code, run Stages 1 to 3 of its recipe and report the best checkpoint.
    \item \textbf{Other baselines.} We evaluate the released checkpoints of Qwen3-VL-4B-Instruct, Qwen3-VL-4B-Thinking, Qwen2.5-VL-7B-Instruct, CoVT-7B~\citep{qin2025covt} and LVR-7B~\citep{li2025latentvisual}.
\end{itemize}

\noindent{\bfseries Latent visual CoT methods.}
Table~\ref{tab:app_latent_cot} lists the latent visual CoT methods under their own base models.
CoVT-7B and LVR-7B build on Qwen2.5-VL-7B while \ours{} builds on Qwen3-VL-4B.

\subsection{Data}
\label{app:eval_data}

Table~\ref{tab:app_benchmarks} lists the 16 benchmarks with the number of questions we evaluate.
Images are passed at their native resolution without a pixel cap.
We use the VLMEvalKit split and scorer of each benchmark, except for PerceptionBench.
PerceptionBench is evaluated outside VLMEvalKit with its official protocol, using GPT-4o-mini as the judge for every model.

\section{Additional Qualitative Results}
\label{app:qualitative_reasoning}

\noindent{\bfseries Perceptual reasoning.}
Figures~\ref{fig:appendix:qualitative_market} and~\ref{fig:appendix:qualitative_desk} show more examples in the style of Figure~\comtmainref{fig:experiments:qualitative_reasoning}, each with three questions about one image.
Across questions on the same image, \ours{} grounds the objects that each question names.

\noindent{\bfseries Analytical reasoning.}
Figure~\ref{fig:experiments:qualitative_math} shows two additional analytical-reasoning examples.

\input{figures/appendix/qualitative_market}
\input{figures/appendix/qualitative_desk}
\input{figures/experiments/qualitative_math}

%% file: figures/appendix/gdino_token_alignment.tex
\begin{center}
    \captionsetup{hypcap=false}
    \includegraphics[width=\linewidth]{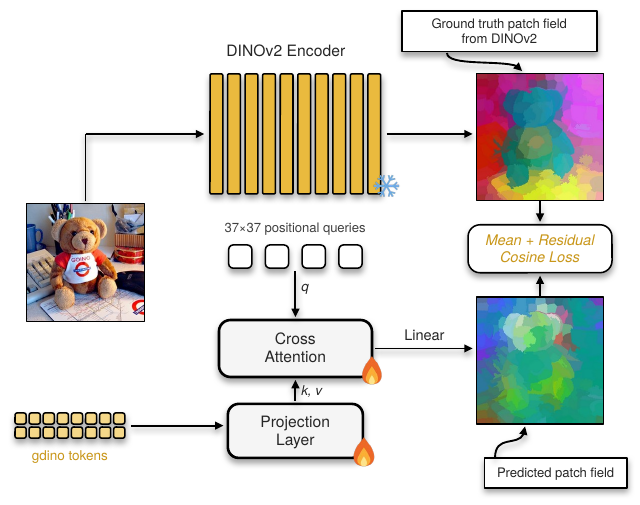}
    \captionof{figure}{
        \textbf{Detailed framework for the \gdino{} token alignment.}
        For visualization, the ground-truth field is shown as a three-component PCA of the DINOv2 features, and the predicted panel shows the attention of the \gdino{} tokens over the image tokens.
        Both panels are averaged within superpixels of the input image.
    }
    \label{fig:appendix:gdino_alignment}
\end{center}

%% file: figures/appendix/gdepth_token_alignment.tex
\begin{center}
    \captionsetup{hypcap=false}
    \includegraphics[width=\linewidth]{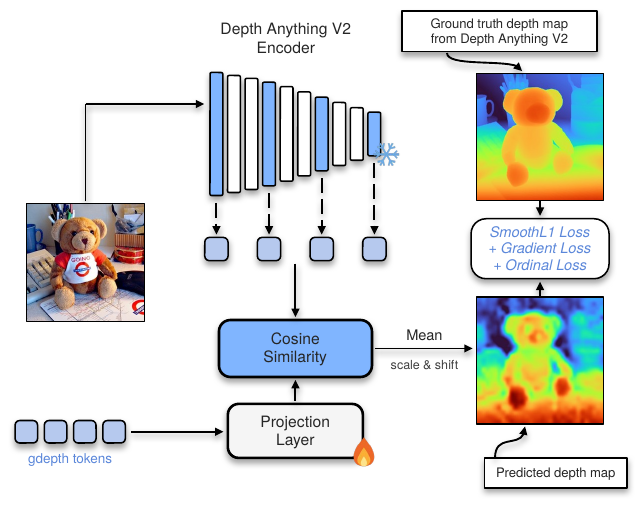}
    \captionof{figure}{
        \textbf{Detailed framework for the \gdepth{} token alignment.}
        Each \gdepth{} token queries one Depth Anything V2 level, and the averaged response maps form the predicted depth map.
    }
    \label{fig:appendix:gdepth_alignment}
\end{center}

%% file: figures/appendix/instance_token_alignment.tex
\begin{center}
    \captionsetup{hypcap=false}
    \includegraphics[width=\linewidth]{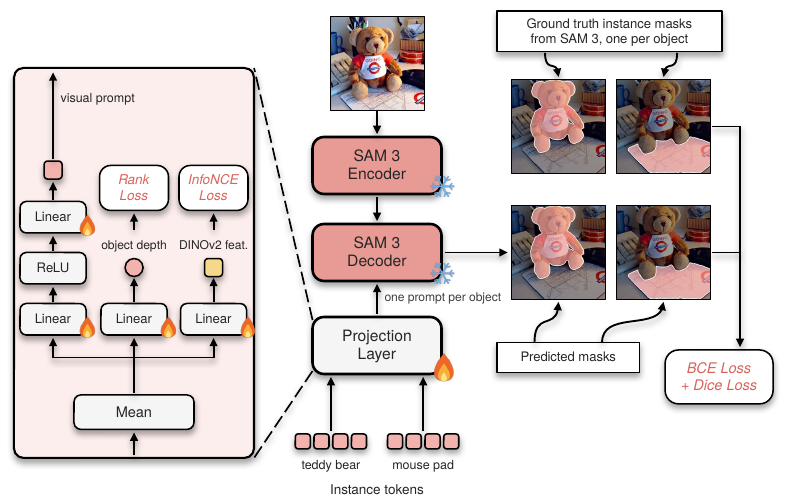}
    \captionof{figure}{
        \textbf{Detailed framework for the \local{} token alignment.}
        Each object is grounded by its own \local{} group and therefore yields its own visual prompt for the frozen SAM~3 decoder.
        The same pooled hidden state also feeds the object depth and appearance heads.
    }
    \label{fig:appendix:instance_alignment}
\end{center}

%% file: figures/appendix/empty_token.tex
\begin{figure*}[t]
    \centering
    \includegraphics[width=\textwidth]{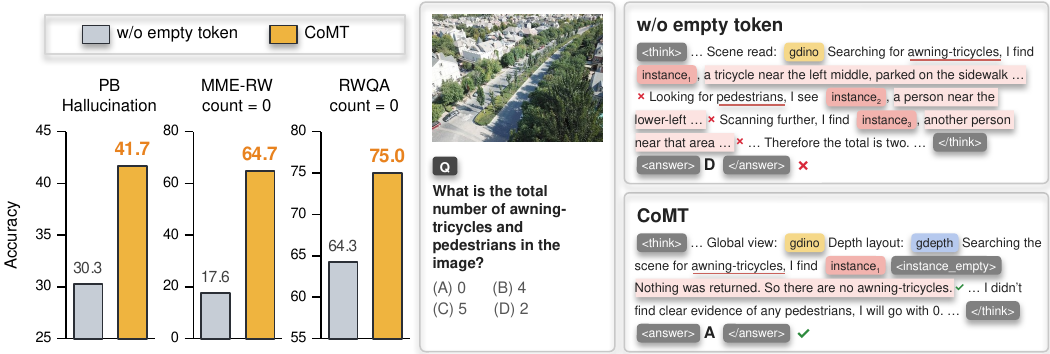}
    \caption{
        \textbf{Effect of the empty token.}
        Left: accuracy on the hallucination category of PB (271 questions) and on the count = 0 questions of MME-RW (17) and RWQA (28), for \ours{} and an earlier checkpoint trained without the empty token (\localempty{}).
        Right: an MME-RW question whose answer is 0, with excerpted reasoning.
        Without the empty token every \local{} group is closed as found, and the model grounds a tricycle and two pedestrians that are not in the image.
        \ours{} closes its search with \localempty{} and answers 0.
    }
    \label{fig:appendix:empty_token}
\end{figure*}

%% file: figures/appendix/bottleneck_mask.tex
\begin{center}
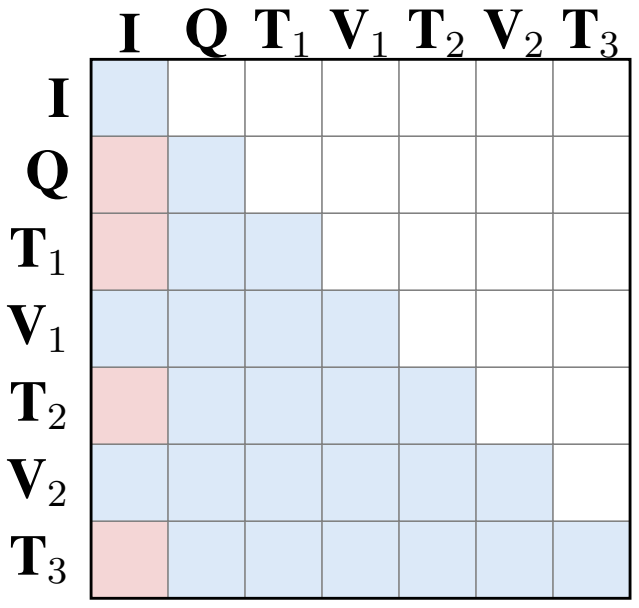

    \captionsetup{hypcap=false}
    \resizebox{0.5\columnwidth}{!}{\input{figures/appendix/bottleneck_mask_artwork}}
    \captionof{figure}{
        \textbf{Attention mask of a bottlenecked example.}
        Rows are queries and columns are keys.
        I, Q, T and V denote image, question, text and visual pad tokens.
        Red entries are removed by the bottleneck.
    }
    \label{fig:appendix:bottleneck_mask}
\end{center}

%% file: figures/appendix/bottleneck_mask_artwork.tex
\begingroup
\definecolor{comtVisible}{HTML}{DCE9F8}
\definecolor{comtBlocked}{HTML}{F4D6D6}

\begin{tikzpicture}[x=0.57cm,y=-0.57cm,line cap=rect,line join=miter]
    \path[use as bounding box] (-0.68,-0.02) rectangle (7.04,7.72);

    \node[font=\large\bfseries] at (0.5,0.24) {I};
    \node[font=\large\bfseries] at (1.5,0.24) {Q};
    \node[font=\large\bfseries] at (2.5,0.24) {T$_1$};
    \node[font=\large\bfseries] at (3.5,0.24) {V$_1$};
    \node[font=\large\bfseries] at (4.5,0.24) {T$_2$};
    \node[font=\large\bfseries] at (5.5,0.24) {V$_2$};
    \node[font=\large\bfseries] at (6.5,0.24) {T$_3$};

    \node[anchor=east,font=\large\bfseries] at (-0.06,1.08) {I};
    \node[anchor=east,font=\large\bfseries] at (-0.06,2.08) {Q};
    \node[anchor=east,font=\large\bfseries] at (-0.06,3.08) {T$_1$};
    \node[anchor=east,font=\large\bfseries] at (-0.06,4.08) {V$_1$};
    \node[anchor=east,font=\large\bfseries] at (-0.06,5.08) {T$_2$};
    \node[anchor=east,font=\large\bfseries] at (-0.06,6.08) {V$_2$};
    \node[anchor=east,font=\large\bfseries] at (-0.06,7.08) {T$_3$};

    \foreach \i in {0,...,6} {
        \foreach \j in {0,...,6} {
            \ifnum\j>\i
                \def\cellfill{white}
            \else
                \def\cellfill{comtVisible}
            \fi
            \ifnum\j=0
                \ifnum\i=1
                    \def\cellfill{comtBlocked}
                \else\ifnum\i=2
                    \def\cellfill{comtBlocked}
                \else\ifnum\i=4
                    \def\cellfill{comtBlocked}
                \else\ifnum\i=6
                    \def\cellfill{comtBlocked}
                \fi\fi\fi\fi
            \fi
            \filldraw[fill=\cellfill,draw=gray,line width=0.28pt]
                (\j,0.58+\i) rectangle (\j+1,1.58+\i);
        }
    }
    \draw[black,line width=0.60pt] (0,0.58) rectangle (7,7.58);
\end{tikzpicture}
\endgroup

%% file: figures/appendix/sft_data_pipeline.tex
\begin{figure*}[t]
    \centering
    \includegraphics[width=\textwidth]{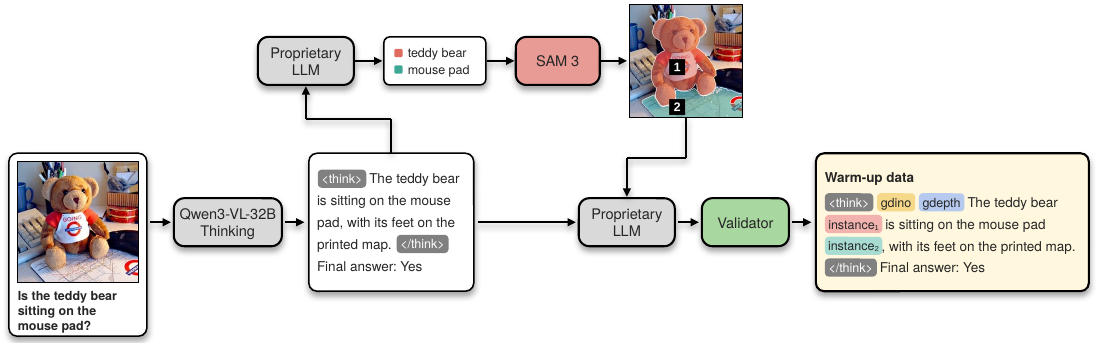}
    \caption{
        \textbf{Warm-up data construction.}
        Qwen3-VL-32B-Thinking writes a reasoning chain, a proprietary LLM extracts the objects to ground, and SAM~3 segments each of them.
        A proprietary LLM reads the numbered Set-of-Mark image and rewrites the chain with one \local{} group per object, and a validator checks the result.
    }
    \label{fig:appendix:sft_data}
\end{figure*}

%% file: tables/appendix/training_configuration.tex
\begin{table}[t]
    \centering
    \tablestyle
    \setlength{\tabcolsep}{4pt}
    \begin{tabular}{@{}l l@{}}
        \toprule
        \textbf{Hyperparameter} & \textbf{Value} \\
        \midrule
        \multicolumn{2}{@{}l}{\textit{Stage 1: warm-up}} \\
        initialization & Qwen3-VL-4B-Instruct \\
        optimizer & AdamW, $(0.9,0.999)$, weight decay 0 \\
        learning rate & $5\times10^{-6}$, cosine, 3\% warm-up \\
        gradient clipping & 1.0 \\
        batch size / steps & 32 / 400 (one epoch) \\
        $\lambda_{\mathrm{gdino}}$ / $\lambda_{\mathrm{gdepth}}$ / $\lambda_{\mathrm{mask}}$ & 0.3 / 0.3 / 0.4 \\
        $\lambda_{\mathrm{odepth}}$ / $\lambda_{\mathrm{odino}}$ & 0.3 / 0.3 \\
        $\lambda_{\mathrm{empty}}$ / $\lambda_{\mathrm{pt}}$ & 0.09 / 0.1 \\
        $\lambda_{\nabla}$ / $\lambda_{\mathrm{ord}}$ / $N_{\mathrm{ord}}$ & 0.5 / 0.25 / 2,048 \\
        $\ell_1,\dots,\ell_4$ & 4, 11, 17, 23 \\
        $m_{\mathrm{d}}$ / $\tau_{\mathrm{nce}}$ / $N_{\mathrm{q}}$ & 0.1 / 0.07 / 4,096 \\
        $T_0$ / $T_{\mathrm{peak}}$ / $p_{\min}$ / $p_{\max}$ & 50 / 225 / 0.3 / 0.5 \\
        \midrule
        \multicolumn{2}{@{}l}{\textit{Stage 2: RL}} \\
        optimizer & AdamW, weight decay 0.01 \\
        learning rate & $1\times10^{-6}$, constant, 40 warm-up steps \\
        gradient clipping & 1.0 \\
        steps & 150 \\
        $N_{\mathrm{keep}}\times G$ & $32\times8$ \\
        policy updates per step & 2 (16 prompts each) \\
        max.\ response length & 12,288 tokens \\
        rollout sampling & temperature 1.0, top-p 1.0 \\
        $\epsilon_{\mathrm{l}}$ / $\epsilon_{\mathrm{h}}$ & $3\times10^{-4}$ / $4\times10^{-4}$ \\
        $N_{\mathrm{draw}}$ / $\rho$ & 128 / 0.25 \\
        $w_a$ / $w_f$ / $r_{\mathrm{trunc}}$ & 0.8 / 0.3 / $-1.5$ \\
        $B_{\mathrm{long}}$ / $B_{\mathrm{short}}$ / $L_{\mathrm{ramp}}$ & 8,192 / 4,096 / 4,096 \\
        $w_{\mathrm{g}}$ / $w_{\mathrm{g}}^{q}$ / $w_{\mathrm{d}}$ / $w_{\mathrm{d}}^{q}$ & 0.08 / 0.02 / 0.08 / 0.02 \\
        $w_{\mathrm{s}}$ / $w_{\mathrm{s}}^{q}$ / $w_{\mathrm{pt}}$ & 0.12 / 0.03 / 0.02 \\
        $w_{\mathrm{pen}}$ / $J_{\max}$ & 0.05 / 10 \\
        $\mathcal{I}_{\mathrm{g}}$ / $\mathcal{I}_{\mathrm{d}}$ & $[0,0.8]$ / $[0.5,0.9]$ \\
        $\mathcal{I}_{\mathrm{iou}}$ / $\mathcal{I}_{\cos}$ / $\mathcal{I}_{\mathrm{area}}$ & $[0.2,0.8]$ / $[0,0.8]$ / $[0.1,0.5]$ \\
        $\eta$ / $N_{\mathrm{cnt}}$ & 0.2 / 6 \\
        $N_{\mathrm{inst}}$ / $u_{\mathrm{det}}$ / $u_{\mathrm{unc}}$ / $\theta_{\mathrm{dup}}$ & 10 / 0.5 / 0.3 / 0.5 \\
        $\beta$ & 0.5 \\
        $\gamma_0$ / $\gamma_{\mathrm{end}}$ / $T_{\gamma}$ & 0.1 / 0.005 / 50 \\
        $\lambda_{\mathrm{head}}$ / head learning rate & 0.1 / $1\times10^{-5}$ \\
        \bottomrule
    \end{tabular}
    \caption{\textbf{Hyperparameters of \ours{}.} Symbols are defined in App.~\ref{app:sft_losses} to~\ref{app:training_details}.}
    \label{tab:training_details}
\end{table}

%% file: tables/appendix/latent_cot_comparison.tex
\begin{table*}[t]
    \centering
    \fontsize{6.9}{8.2}\selectfont
    \renewcommand{\arraystretch}{1.12}
    \setlength{\tabcolsep}{0.15pt}
\begin{tabularx}{\textwidth}{@{}l
        *{3}{>{\hsize=.94\hsize\centering\arraybackslash}X}
        >{\hsize=1.30\hsize\centering\arraybackslash}X
        *{5}{>{\hsize=.94\hsize\centering\arraybackslash}X}
        *{2}{>{\hsize=1.06\hsize\centering\arraybackslash}X}
        >{\hsize=1.30\hsize\centering\arraybackslash}X
        *{4}{>{\hsize=.94\hsize\centering\arraybackslash}X}
        *{3}{>{\hsize=1.00\hsize\centering\arraybackslash}X}@{}}
        \toprule
        & \multicolumn{11}{c}{\textbf{Perception-centric}}
        & \multicolumn{5}{c}{\textbf{Reasoning-centric}}
        & \multicolumn{3}{c}{\textbf{Average}} \\
        \cmidrule(lr){2-12}
        \cmidrule(lr){13-17}
        \cmidrule(l){18-20}
        \textbf{Model}
        & \shortstack{\textbf{CV}\\\textbf{2D}}
        & \shortstack{\textbf{CV}\\\textbf{3D}}
        & \textbf{PB}
        & {\fontsize{6.2}{7.2}\selectfont\bfseries BLINK}
        & \shortstack{\textbf{RW}\\\textbf{QA}}
        & \textbf{V$^*$}
        & \shortstack{\textbf{HR}\\\textbf{4K}}
        & \shortstack{\textbf{HR}\\\textbf{8K}}
        & \shortstack{\textbf{MME}\\\textbf{-RW}}
        & {\fontsize{6.0}{7.1}\selectfont\bfseries MMT}
        & {\fontsize{6.0}{7.1}\selectfont\bfseries Hallu}
        & {\fontsize{6.1}{7.2}\selectfont\bfseries MMMU}
        & {\fontsize{6.1}{7.2}\selectfont\bfseries MathV}
        & \textbf{CX-R}
        & \textbf{CX-D}
        & \shortstack{\textbf{MM}\\\textbf{Star}}
        & \shortstack{\textbf{Avg}\\\textbf{(P)}}
        & \shortstack{\textbf{Avg}\\\textbf{(R)}}
        & \shortstack{\textbf{Avg}\\\textbf{(All)}} \\
        \midrule
        \multicolumn{20}{@{}l}{\textit{Qwen2.5-VL-7B family}} \\
        Qwen2.5-VL-7B-Instruct & 75.0 & 75.4 & 24.8 & 56.1 & 68.0 & 76.4 & 68.9 & 67.0 & 44.5 & 61.9 & 69.7 & 52.0 & 67.5 & 37.7 & 77.5 & 64.1 & 62.5 & 59.8 & 61.7 \\
        \hspace{1em}+ CoVT-7B & 75.2 & 84.1 & 25.8 & 56.0 & 71.0 & 78.0 & 73.0 & 70.0 & 50.0 & 62.2 & 67.1 & 52.0 & 67.4 & 39.0 & 68.0 & 65.0 & 64.8 & 58.3 & 62.7 \\
        \hspace{1em}+ LVR-7B & 74.0 & 75.5 & 24.9 & 49.6 & 66.9 & 81.7 & 70.4 & 66.6 & 49.6 & 59.6 & 63.7 & 50.7 & 65.5 & 31.6 & 54.2 & 62.6 & 62.0 & 52.9 & 59.2 \\
        \midrule
        \multicolumn{20}{@{}l}{\textit{Qwen3-VL-4B family}} \\
        Qwen3-VL-4B-Instruct & 77.5 & 91.6 & 30.3 & 66.4 & 72.0 & 71.2 & 71.8 & 72.3 & 46.3 & 65.5 & 71.0 & 61.6 & 73.3 & 41.7 & 79.2 & 67.9 & 66.9 & 64.7 & 66.2 \\
        \rowcolor{comtBg}
        \hspace{1em}\textbf{+ \ours{}} & 82.8 & 92.9 & 29.8 & 66.5 & 72.0 & 80.6 & 82.5 & 78.9 & 56.9 & 68.8 & 74.2 & 65.7 & 77.6 & 49.9 & 85.0 & 70.7 & 71.4 & 69.8 & 70.9 \\
        \bottomrule
    \end{tabularx}
    \caption{
        \textbf{Latent visual CoT methods and their base models.}
        Each method is listed under its own base model, since the methods use different backbones.
        All rows are evaluated with the protocol of App.~\ref{app:eval}; the Qwen2.5-VL-7B-Instruct, CoVT-7B, Qwen3-VL-4B-Instruct and \ours{} rows are those of Table~\comtmainref{tab:main_results}.
    }
    \label{tab:app_latent_cot}
\end{table*}

%% file: tables/appendix/eval_decoding.tex
\begin{table*}[t]
    \centering
    \begin{minipage}[t]{0.52\textwidth}
        \vspace{0pt}
        \centering
        \tablestyle
        \setlength{\tabcolsep}{4pt}
        \begin{tabular}{@{}lcccl@{}}
        \toprule
        \textbf{Model} & \textbf{Temp.} & \textbf{Top-$p$} & \textbf{Top-$k$} & \textbf{Prompt} \\
        \midrule
        \ours{} & 1.0 & 0.95 & 20 & Vero \\
        Vero & 1.0 & 0.95 & 20 & Vero \\
        Qwen3-VL-4B-Instruct & 1.0 & 0.95 & 20 & native \\
        Qwen3-VL-4B-Thinking & 1.0 & 0.95 & 20 & native \\
        CoVT-4B & \multicolumn{3}{c}{greedy} & CoVT \\
        Qwen2.5-VL-7B-Instruct & \multicolumn{3}{c}{greedy} & native \\
        CoVT-7B & \multicolumn{3}{c}{greedy} & CoVT \\
        LVR-7B & \multicolumn{3}{c}{greedy} & LVR \\
        \bottomrule
    \end{tabular}
        \caption{\textbf{Decoding settings at evaluation.} Prompt is the system prompt; ``native'' denotes the default prompt of the model.}
        \label{tab:app_decoding}
    \end{minipage}\hfill
    \begin{minipage}[t]{0.44\textwidth}
        \vspace{0pt}
        \centering
        \tablestyle
        \begin{tabular}{@{}llr@{}}
        \toprule
        \textbf{Benchmark} & \textbf{Group} & \textbf{Questions} \\
        \midrule
        PerceptionBench & Perception & 3,000 \\
        CV-Bench 2D & Perception & 1,438 \\
        CV-Bench 3D & Perception & 1,200 \\
        BLINK & Perception & 1,901 \\
        RealWorldQA & Perception & 765 \\
        V$^*$ & Perception & 191 \\
        HR-Bench 4K & Perception & 800 \\
        HR-Bench 8K & Perception & 800 \\
        MME-RealWorld-Lite & Perception & 1,919 \\
        MMT-Bench & Perception & 3,127 \\
        HallusionBench & Perception & 951 \\
        MMMU & Reasoning & 900 \\
        MathVista & Reasoning & 1,000 \\
        CharXiv reasoning & Reasoning & 1,000 \\
        CharXiv descriptive & Reasoning & 4,000 \\
        MMStar & Reasoning & 1,500 \\
        \bottomrule
    \end{tabular}
        \caption{\textbf{Evaluation benchmarks.} All benchmarks report accuracy, and HallusionBench reports question-level accuracy (aAcc).}
        \label{tab:app_benchmarks}
    \end{minipage}
\end{table*}

%% file: figures/appendix/qualitative_market.tex
\begin{figure*}[p]
    \centering
    \includegraphics[width=0.85\textwidth]{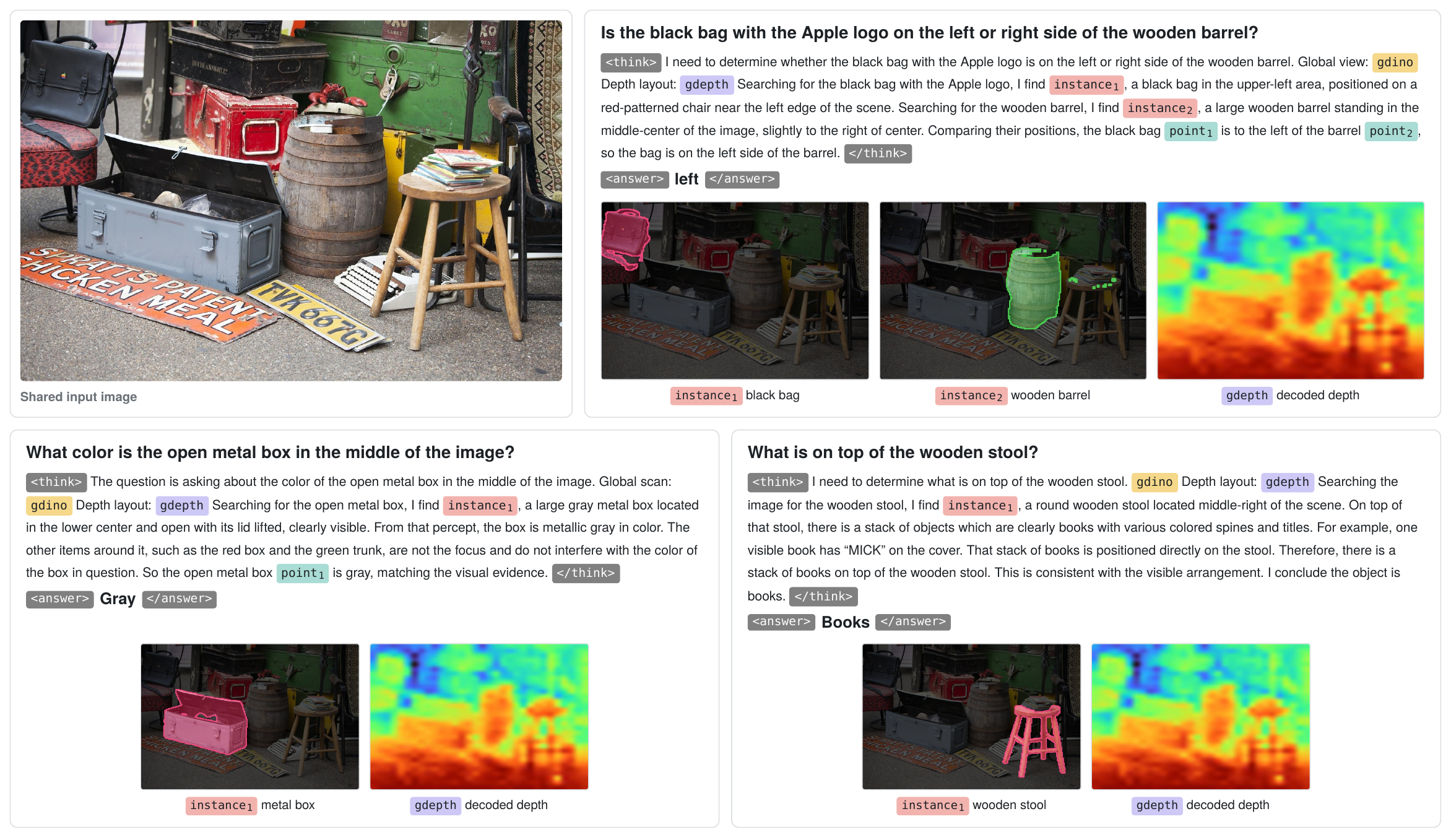}
    \caption{
        \textbf{Additional multimodal reasoning chains on a market scene.}
        For three questions about the same image, \ours{} grounds the objects each question names with \local{} tokens.
        The masks and depth maps below each chain are decoded for visualization only.
    }
    \label{fig:appendix:qualitative_market}
\end{figure*}

%% file: figures/appendix/qualitative_desk.tex
\begin{figure*}[p]
    \centering
    \includegraphics[width=0.85\textwidth]{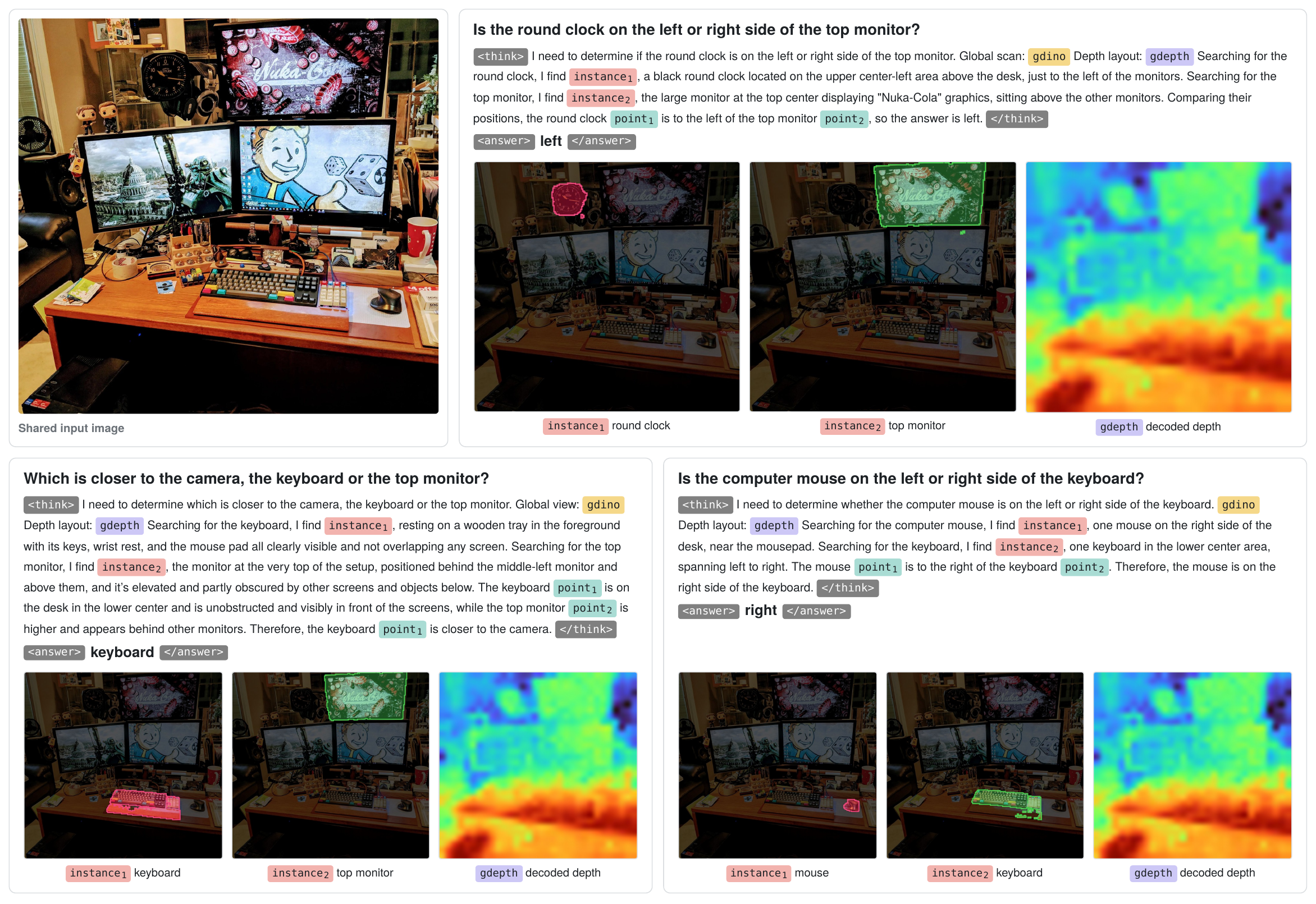}
    \caption{
        \textbf{Additional multimodal reasoning chains on a desk scene.}
        \ours{} answers two relative-position questions and one depth question about the same image, grounding a different pair of objects for each.
        The masks and depth maps below each chain are decoded for visualization only.
    }
    \label{fig:appendix:qualitative_desk}
\end{figure*}

%% file: figures/experiments/qualitative_math.tex
\begin{figure*}[t]
    \centering
    \includegraphics[width=0.98\textwidth]{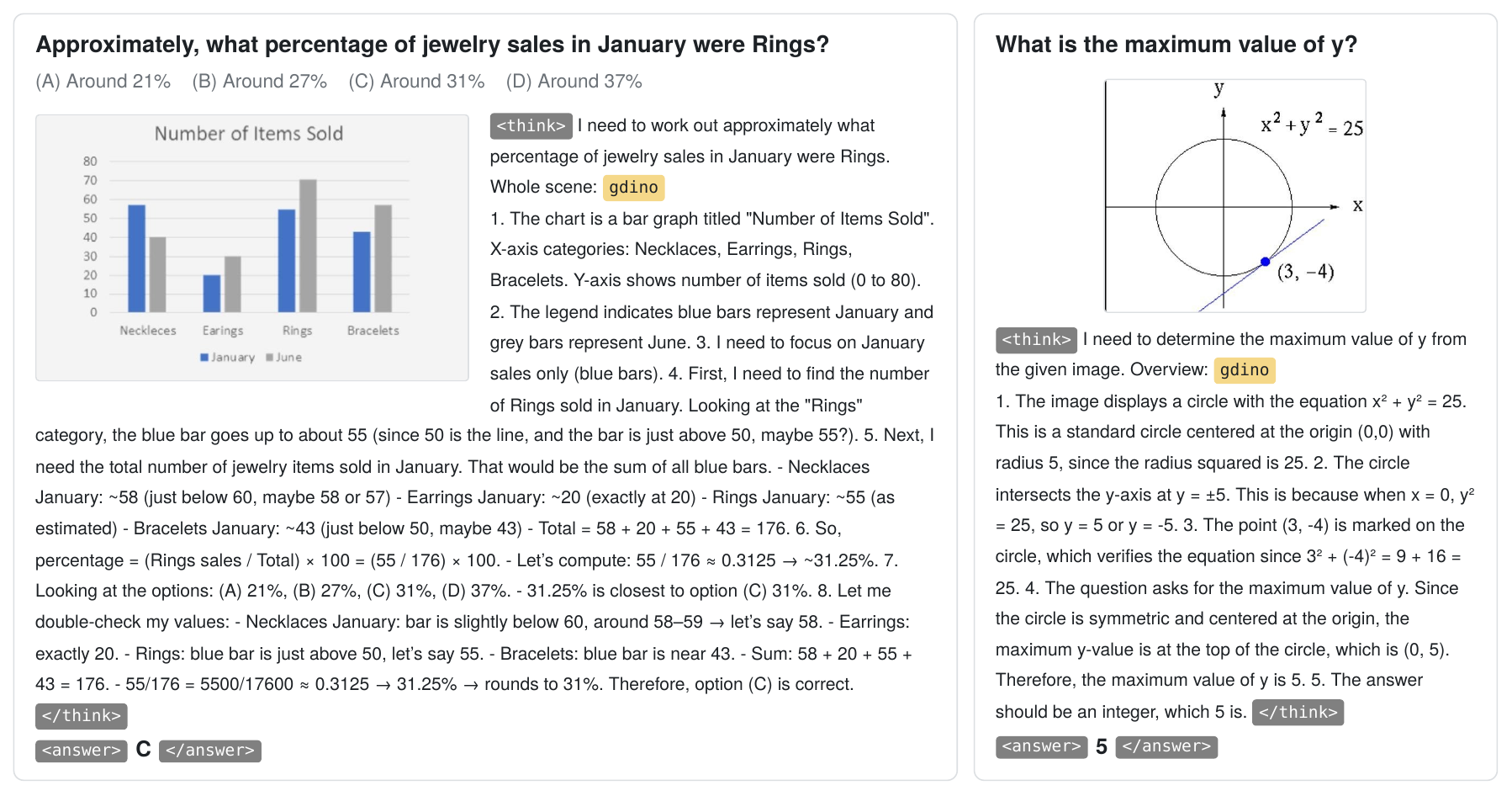}
    \caption{
        \textbf{\ours{} on analytical reasoning.}
        On two MathVista problems, a bar chart and a geometry problem, \ours{} emits one group of \gdino{} tokens and then carries out the derivation in text.
    }
    \label{fig:experiments:qualitative_math}
\end{figure*}